\documentclass[letterpaper]{article} 
\usepackage[preprint]{aaai2027}  
\usepackage[hyphens]{url}  
\usepackage{graphicx} 
\usepackage{natbib}  
\usepackage{caption} 
\usepackage{algorithm}
\usepackage{algorithmic}

\usepackage{amsmath}
\usepackage{amssymb}
\usepackage{amsthm}
\usepackage{mathtools}
\usepackage{bm}

\newtheorem{theorem}{Theorem}
\newtheorem{lemma}{Lemma}
\newtheorem{corollary}{Corollary}
\newtheorem{assumption}{Assumption}

\newcommand{\E}{\mathbb{E}}
\newcommand{\ind}{\mathbf{1}}
\newcommand{\Prob}{\mathbb{P}}
\newcommand{\Real}{\mathbb{R}}

\newcommand{\meanstd}[2]{%
  #1$\pm$#2%
}
\newcommand{\bestmeanstd}[2]{%
  \textbf{#1$\pm$#2}%
}

\newcommand{\nrf}{D}
\newcommand{\rbf}{\mathbf{r}}
\newcommand{\Ybf}{\mathbf{Y}}

\newcommand{\bbSig}{\boldsymbol{\Sigma}}
\newcommand{\bbPhi}{\boldsymbol{\Phi}}
\newcommand{\bbphi}{\boldsymbol{\phi}}
\newcommand{\bbtheta}{\boldsymbol{\theta}}
\newcommand{\Acal}{\mathcal{A}}

\newcommand{\Dcal}{\mathcal{D}}
\newcommand{\Ecal}{\mathcal{E}}
\newcommand{\Fcal}{\mathcal{F}}
\newcommand{\Hcal}{\mathcal{H}}
\newcommand{\Gcal}{\mathcal{G}}
\newcommand{\Tcal}{\mathcal{T}}
\newcommand{\Ncal}{\mathcal{N}}
\newcommand{\GP}{\mathcal{GP}}
\newcommand{\Cat}{\mathrm{Cat}}
\newcommand{\pa}{\mathrm{pa}}
\newcommand{\BR}{\mathrm{BR}}
\newcommand{\HV}{\mathrm{HV}}
\newcommand{\HVI}{\mathrm{HVI}}

\newcommand{\jj}{\mathbf{j}}
\newcommand{\jstar}{\mathbf{j}^{\star}}
\newcommand{\jt}{\mathbf{j}_{t}}

\newcommand{\ftil}{\widetilde{f}}

\newcommand{\sig}{\sigma}

\newcommand{\zbf}{\mathbf{z}}
\newcommand{\xbf}{\mathbf{x}}
\newcommand{\abf}{\mathbf{a}}

\DeclareMathOperator*{\argmax}{arg\,max}

\title{Causal Bayesian Optimization with Mechanism-Adaptive Kernel Ensembles}
\author{
    Heng Zhang,
    Qin Lu\corresponding
}

\affiliations{
    University of Georgia\\
    Athens, GA, USA\\
    hz39726@uga.edu, Qin.Lu@uga.edu
}

\begin{document}

\maketitle

\begin{abstract}
A number of applications in science and engineering boil down to optimizing a black-box function with decision variables interacting through a given causal graph. Towards solving such problems under a limited evaluation
budget, causal Bayesian optimization (CBO) relies on the given causal graph to build the causal Gaussian process (GP) surrogate to select interventions judiciously, while the subsequent model-based CBO (MCBO) instead learns the structural mechanisms and
propagates their posterior uncertainty through the graph with established theoretical performance guarantees. However, these existing approaches typically rely on the GP based surrogate model with a single pre-selected kernel function for all the mechanisms in the graph, although the
appropriate kernel may differ across nodes and is generally unknown in
advance. To address this issue, we build on the MCBO framework and put forth a novel variant with {\bf M}echanism-{\bf A}daptive {\bf K}ernel {\bf E}nsembles (abbreviated as "{\bf MAKE}" hereafter). Specifically, MAKE models the response at each node with a finite
ensemble of GPs, which yields a GP mixture posterior with per-GP weight adapted to the observed data. Then, we leverage Thompson sampling (TS) to select the intervention per node by propagating the
sampled structural model through the causal graph. For the single-objective soft-intervention setting, we establish a sublinear cumulative Bayesian regret bound under a well-specified
finite kernel dictionary. A key analytical step controls cross-kernel posterior disagreement through the
predictive information that observations provide about the latent kernel
index. We further extend MAKE to the setting with multiple conflicting
objectives using a TS-based expected hypervolume improvement over possibly optimal intervention sets. Across six single-objective and four
multi-objective causal and function-network benchmarks, the proposed MAKE achieves competitive performance relative to the state-of-the-art alternatives.
\end{abstract}

\section{Introduction}
\label{sec:intro}

Many scientific and engineering decisions require interventions in systems
whose variables interact through known causal structures~\cite{pearl2009causality}. Since each
intervention may involve a physical experiment, a clinical study, or an
operational change, solving such problems can only afford a limited number of evaluations. Towards this, causal Bayesian optimization (CBO) uses the graph to guide this search for hard interventions
\citep{aglietti2020cbo}, while model-based (M) CBO learns
the individual structural mechanisms and propagates uncertainty through the
network \citep{sussex2023mcbo}. This mechanism-level representation can make
use of observations from intermediate variables, but it also makes the final
decision sensitive to the surrogate model used at every node.

In MCBO, each mechanism leverages the Gaussian process (GP) based surrogate, whose behavior is governed by its kernel function~\cite{rasmussen2006gp}. In a causal network, different mechanisms may exhibit
different smoothness and functional structure, and their appropriate kernels
are not generally known before data collection. Since local posterior
uncertainty is propagated through the graph, uncertainty over these kernel
choices should also be judiciously represented at the mechanism level. The resulting
challenge is to incorporate kernel uncertainty without losing the structural
decomposition and differentiable propagation used by model-based methods.

To address this problem, we propose MAKE (abbreviated for ``Mechanism-Adaptive Kernel Ensembles") by combining mechanism-wise GP ensembles with
Thompson sampling (TS) through the causal graph. Each node maintains posterior
support over a finite kernel dictionary, and a sampled structural model is used
to select the next intervention. This connects local model uncertainty with
exploration at the intervention level and applies to both scalar and vector
optimization objectives. 

Our main contributions are:
\begin{itemize}
    \item We introduce MAKE, which represents kernel uncertainty separately at each structural mechanism and propagates a joint posterior draw through the causal graph using TS. 
    \item We establish a sublinear cumulative Bayesian regret bound for single-objective soft interventions, using predictive information about the latent kernel index to control disagreement across kernel-specific posteriors.
    \item We generalize the MAKE framework to the multi-objective (MO) setting. The resulting MO-MAKE uses the propagated function posterior samples to form hypervolume improvement based acquisition function for both the soft and hard interventions.
    \item We evaluate the methods on ten causal and function-network benchmarks, where MAKE obtains the best or tied-best final mean result on eight tasks.
\end{itemize}


\section{Related Work and Preliminaries}
\label{sec:setup}

\subsection{Related Works}
\label{sec:related}

CBO has developed along complementary choices of
intervention class and surrogate structure. The original CBO framework
combines causal information with Bayesian optimization to select intervention
sets and values \citep{aglietti2020cbo}. Subsequent work considers dynamic
systems, constrained optimization, and functional interventions
\citep{aglietti2021dcbo,aglietti2023ccbo,gultchin2023fcbo}. MCBO models the
structural mechanisms directly and propagates uncertainty through the graph,
linking causal optimization to Bayesian optimization of function networks
\citep{sussex2023mcbo,astudillo2021bofn}. MAKE follows this mechanism-level
representation and adds posterior uncertainty over the kernel assigned to each
mechanism.

Uncertainty in GP specification has been addressed through Bayesian treatment
of hyperparameters and through surrogate ensembles. Fully Bayesian BO
integrates GP hyperparameter uncertainty instead of relying on a single point
estimate \citep{snoek2012practical}, while EGP-TS constructs a finite GP
mixture, updates posterior model weights using marginal likelihoods, and
applies Thompson sampling to the resulting posterior \citep{lu2023egp}.
Posterior sampling has also been studied as a general decision rule, for
kernelized bandits, and under mixture priors
\citep{russo2014,chowdhury2017,hong2022mixture}. MAKE brings these ideas to a
causal function network by sampling a kernel and a function at every node and
propagating the joint draw through the graph.

Multi-objective Bayesian optimization aims to recover a finite
approximation of the Pareto front under a limited evaluation budget.
Existing approaches use scalarization, posterior sampling,
information-theoretic search, and hypervolume-based acquisition
functions to balance improvement across conflicting objectives
\citep{knowles2006parego,bradford2018tsemo,daulton2020qehvi,daulton2021qnehvi,paria2020flexible,hernandez2016predictive,belakaria2019max}.
MOCBO extends this setting to causal interventions by identifying
multi-objective POMISs from the graph and decomposing the remaining search
over their intervention-value domains \citep{bhatija2025mocbo}. MO-MAKE
uses the same graph-based candidate-set reduction, but replaces
set-specific black-box surrogates with a shared mechanism-level posterior
that is propagated to all objective nodes.

\subsection{Problem Formulation}
Consider a known and fixed directed acyclic graph (DAG) $\Gcal :=\{{\cal
V}, {\cal E} \}$, where the vertex set ${\cal V}:=\{v_1, \ldots, v_N\}$
collects the $N$ nodes in topological order and the edge set
${\cal E} \subseteq {\cal V}\times {\cal V}$ encodes the
inter-connectivity among the nodes. Associating with node $v_n$ a random
variable ${ x}_n$, and letting ${\bf p}_n := \{{ x}_{n'} : (v_{n'}, v_n) \in
{\cal E}\}$ collect the variables at the parents of $v_n$, a structural
causal model (SCM) specifies \emph{how} $x_n$ is generated
from its direct causes and exogenous intervention/action ${a}_n$. Under the {\it soft} intervention, the SCM is given by~\cite{eberhardt2007interventions}
\begin{align}
{ x}_n &=  {f}_n\big(\zbf_n\big) + {\epsilon}_n, \qquad
\zbf_n = \big[{\bf p}_n^\top,\; { a}_n\big]^\top    \label{eq:scm}
\end{align}
where $\{{ f}_n\}_{n=1}^N$ are unknown (possibly nonlinear) causal mechanisms, and
$\{\boldsymbol{\epsilon}_n\}_{n=1}^N$ are mutually independent exogenous noise terms. Such intervention corresponds to a nontrivial
choice of $a_n$ that perturbs the conditional $p({x}_n \,|\, {\bf p}_n,
{a}_n)$ without severing the dependence of $x_n$ on its parents, as arises,
e.g., when a drug dosage modulates, rather than overrides, a
physiological response. 

Alternatively, the \emph{hard} intervention in the sense of Pearl's do-operator, ${\rm do}({ x}_n = { a}_n)$, emerges as the special case
where the action forces the assignment ${ x}_n = { a}_n$ regardless of ${\bf p}_n$. The goal is to select an intervention target set ${\cal I}\subseteq {\cal V}\setminus \{v_N\} $ along with its associated values ${\bf a}_{\cal I}:=\{{ a}_n:n\in {\cal I}\}$.
When node $v_n$ is in ${\cal I}$, $f_n$ is replaced by the intervention ${\bf a}_n$ and all edges incoming
to $v_n$ are removed from $\Gcal$; Otherwise, not intervening at $v_n$ corresponds
to a null action leaving $f_n$ unaltered. This yields
\begin{equation}
{ x}_n =
\begin{cases}
{ a}_n, & v_n\in {\cal I},\\
{ f}_n({\bf z}_n)+{\epsilon}_n, & v_n\notin {\cal I}.
\end{cases}
\end{equation}
In both cases, the variable at the terminal node, $y := x_N$, is designated as the target
(reward) to be maximized and there is no intervention to be performed at the node $N$ without loss of generality, which yields
\begin{align}
y &= g ({\bf a}; {\cal F}) + {\epsilon}_N, \quad g ({\bf a}; {\cal F}):= f_N({\bf z}_N), \quad
{ a}_N = { 0}\; \label{eq:obs}
\end{align}
where we use $g$ to represent the mapping from ${\bf a}:=[a_1,\ldots, a_N]^\top$ to the final reward $y$, which is given by the composition of ${\cal F}:=\{f_n\}_{n=1}^N$.

\noindent{\bf Problem Statement.} Given ${\cal G}$, the goal is to seek the optimal intervention $\{{\bf a}_n\}_{n=1}^N$ so as to maximize the reward $y$ without knowing the analytic expression of $\{f_n\}_{n=1}^N$. Causal Bayesian optimization relies on the nodal observations to learn the probabilistic function mappings $\{f_n\}_{n=1}^N$, based on which interventions are selected judiciously.

\subsection{Model-based CBO}\label{sec:MCBO}

MCBO~\citep{sussex2023mcbo} provides a principled framework to cope with
both soft and hard interventions. Since the mechanisms $\{f_n\}_{n=1}^N$
are unknown, the expected reward $\mu(\abf) :=
\mathbb{E}_{\boldsymbol{\epsilon}}[\, y \,|\, \abf\,]$ is a black-box
objective that must be optimized from sequentially collected
interventional data. Rather than placing a surrogate directly on the
action--reward map $\abf \mapsto y$, as in model-free CBO
approaches~\citep{aglietti2020cbo}, MCBO learns a full system model by
positing a separate Gaussian process (GP) prior $f_n \sim {\cal GP}(0,
\kappa_n)$ per node, where the kernel $\kappa_n$ encodes the similarity
between any two function values through their corresponding inputs.
Collecting the per-node input--output pairs ${\cal D}_{n,t} :=
\{(\zbf_{n,\tau}, x_{n,\tau})\}_{\tau=1}^{t}$ accrued over interventions,
where $\zbf_{n,\tau} := [{\bf p}_{n,\tau}^\top, a_{n,\tau}]^\top$ stacks the
parent values and the action at node $v_n$, the posterior of $f_n$ is
available in closed form as~\citep{rasmussen2006gp}
\begin{align}
    p\big(f_n({\bf z}) \,|\, {\cal D}_{n,t}\big) \;=\; {\cal N}\big(f_n({\bf
    z});\, \mu_{n,t}({\bf z}),\, \sigma^2_{n,t}({\bf z})\big),
    \label{eq:GP}
\end{align}
with mean $\mu_{n,t}({\bf z})$ and variance $\sigma^2_{n,t}({\bf z})$
obtained from $\kappa_n$ evaluated on ${\cal D}_{n,t}$.

Exploration is guided by the optimism-in-the-face-of-uncertainty
principle. Per iteration $t$, the posteriors \eqref{eq:GP} induce the set of
plausible models ${\cal M}_t := \{\tilde{\bf f} : |\tilde{f}_n({\bf z}) -
\mu_{n,t}({\bf z})| \le \beta_t \sigma_{n,t}({\bf z}),\, \forall n, {\bf
z}\}$, where $\beta_t$ is calibrated so that $\{f_n\}_{n=1}^N \in {\cal
M}_t$ with high probability, and MCBO acts optimistically by selecting
$\abf_{t+1} = \arg\max_{\abf \in {\cal A}} \max_{\tilde{\bf f} \in {\cal
M}_t} \mathbb{E}_{\boldsymbol{\epsilon}}[\tilde{y}]$, with $\tilde{y}$
obtained by propagating actions and epistemic uncertainty through $\Gcal$
in topological order. Since the inner maximization is over a set of
functions, this AF admits no closed form; tractability is restored by
reparameterizing any $\tilde{\bf f} \in {\cal M}_t$ as
\begin{align}
    \tilde{f}_n (\tilde{\bf p}_n, a_n) = \mu_{n,t} (\tilde{\bf p}_n, a_n) +
    \beta_t\, \sigma_{n,t} (\tilde{\bf p}_n, a_n)\, \eta_n
    (\tilde{\bf p}_n, a_n)
    \label{eq:ucb}
\end{align}
with $\tilde{\bf p}_n$ the parent values generated recursively by the
plausible model itself and $\eta_n(\cdot) \in [-1,1]$ free, so that the
inner maximization reduces to one over $\{\eta_n\}_{n=1}^N$, which is
parameterized and optimized jointly with $\abf$ via gradient-based
solvers.

\smallskip
\noindent {\bf Hard interventions.} The preceding discussion presumes that
every node yields an informative observation per round, as is the case
under soft interventions. Hard interventions instead call for two
modifications. First, when node $v_n$ is intervened upon, its value is
fixed externally and thus carries no information about $f_n$; the
resulting observation is therefore excluded from ${\cal D}_{n,t}$, and
only the mechanisms at non-intervened nodes are updated. Uncertainty
propagation likewise proceeds over the mutilated graph
$\Gcal_{\overline{\cal I}}$, with ${\cal I}$ denoting the set of
intervened nodes. Second, the search over $\cal A$ acquires a discrete
component, since one must decide not only \emph{how} but also \emph{where}
to intervene. 
As the number of candidate intervention sets grows combinatorially with
the number of controllable variables, causal BO commonly prunes this
discrete search by exploiting the graph. Intuitively, intervening on a
variable that cannot transmit its effect to the reward $y$, or whose
effect is already mediated by other targets in the set, leaves the
induced reward unchanged, so such sets may be discarded prior to any data
collection. This intuition is formalized through two graph-theoretic
notions. An intervention set is a \emph{minimal intervention set} (MIS) if no
proper subset of its targets yields the same interventional distribution
on $y$ for every SCM compatible with $\Gcal$, redundant targets being thus
excluded. Since an MIS need not contain any optimal intervention, we
restrict the search to the \emph{possibly optimal} MISs (POMIS), each
containing an optimal intervention for at least one compatible
SCM~\citep{lee2018scb}. POMIS is typically a small fraction of all sets, yet
provably retains an optimal one.

\section{Method}
\label{sec:method}
MCBO models the causal mechanisms at all nodes using GPs with a
\emph{single} preselected kernel; see~\eqref{eq:GP}. The suitable kernel,
however, is seldom known in advance, and may well differ across nodes, as
corroborated by the appendix in Fig.~\ref{fig:kw-so-overview}-~\ref{fig:kw-mo-overview}. Moreover, the UCB-based
AF~\eqref{eq:ucb} hinges on the confidence scaling $\beta_t$, whose
theoretically prescribed value is overly conservative in practice, thus
calling for careful tuning. Its evaluation further entails an inner
maximization over the entire set of plausible models ${\cal M}_t$, which,
even after reparameterization, amounts to jointly optimizing the action
$\abf$ along with the $N$ auxiliary functions $\{\eta_n\}_{n=1}^N$ over a
markedly enlarged and nonconvex search space. To address these
limitations, the present section puts forth
\textbf{M}echanism-\textbf{A}daptive \textbf{K}ernel \textbf{E}nsembles
(\textbf{MAKE}) for surrogate modeling, upon which Thompson sampling (TS)
is leveraged to select query points without tuning a UCB confidence
parameter, while
bypassing the maximization over ${\cal M}_t$ altogether.


\subsection{Node-adaptive surrogate model}
To automate the selection of kernel function for the surrogate $f_n$ per node $v_n$, we leverage an ensemble of $J_n$ GPs~\citep{lu2023egp} whose kernels are
distinct members of a finite dictionary $\mathcal{K}_n := \{\kappa^1, \ldots, \kappa^{J_n}\}$, namely,
\begin{equation}
f_n({\bf z}) \sim \sum_{j=1}^{J_n} w_{n,0}^j \, {\cal GP}(0, \kappa^{j}({\bf z}, {\bf z}')), \quad \sum_{j=1}^{J_n} w_{n,0}^j = 1 \label{eq:GPM}
\end{equation}
where $w_{n,0}^j$ is the weight corresponding to the $j$th GP model using kernel $\kappa^j$. Here, we consider the  general case that $\mathcal{K}_n$ is different across nodes. In practice, we can also use the same dictionary for all the nodes, namely $\mathcal{K}_n = {\cal K}\  (\forall n)$

After observing $\mathcal{D}_{n,t}$, the function posterior pdf is given by the following GP mixture
\begin{align}
p(f_n({\bf z})\mid \mathcal{D}_{n,t}) &= \sum_{j=1}^{J_n} w_{n,t}^j \, \mathcal{N}(f_n({\bf z}); \mu_{n,t}^j({\bf z}), (\sigma_{n,t}^j({\bf z}))^2)\label{eq:gp-mixture}
\end{align}
{where $p(f_n(\mathbf{z})|j, \mathcal{D}_{n,t}) := \mathcal{N}(f({\bf z}); \mu_{n,t}^j({\bf z}), (\sigma_{n,t}^j)^2({\bf z}))$} is the posterior of GP model $j$ with mean and variance given in closed-form \citep{rasmussen2006gp}. The per-kernel weight $w^j_{n,t} = \mathbb{P}(j|{\cal D}_{n,t})$ is proportional to the marginal likelihood
$w^j_{n,t} \propto p({\cal D}_{n,t}|j; \hat{\boldsymbol{\theta}}_n^j)$, 
with $\hat{\boldsymbol{\theta}}_n^j$ being the estimated hyperparameters for kernel $\kappa^j$ by maximizing the marginal likelihood.

\subsection{TS for AF design}
Having available function posterior~\eqref{eq:gp-mixture} at the end of iteration $t$, we will employ the TS as the AF to select next interventions. Given the causal graph ${\cal G}$, this entails sampling the causal mechanisms $\tilde{\cal F}_t:=\{\ftil_{n,t}\}_{n=1}^N$ in {\it topological} order of the nodes. For each mechanism $f_n$, sampling from GP mixture is implemented by drawing
the latent kernel index and one posterior function path per node
\begin{equation}
\begin{aligned}
j_{n,t}
&\sim
\Cat({\cal J}_n,{\bf w}_{n,t}),\ \ 
\ftil_{n,t}\sim
p\big(f_n|j_{n,t},\Dcal_{n,t}\big)
\end{aligned}
\label{eq:ts-sample}
\end{equation}
where ${\bf w}_{n,t}:=[w_{n,t}^{(1)},\ldots,w_{n,t}^{(J_n)}]$ and ${\cal J}_n:=\{1,\ldots, J\}$. The two levels of randomness in \eqref{eq:ts-sample} represent different sources of uncertainty. The kernel index $j_{n,t}$ reflects uncertainty
about which dictionary member governs mechanism $n$, while the posterior
path draw reflects within-kernel functional uncertainty. When the weights
are diffuse, the selected kernel can vary across rounds and induce different
sampled structural models. When one member dominates at every modeled node,
MAKE approaches the corresponding fixed-kernel mechanism model.

To enable differentiable implementation, we will adopt random feature (RF) based approximation that transforms a nonparametric GP model to a linear parametric one~\cite{rahimi2008random}. Please refer to App.~\ref{app:rf} for the details about RF-based linear function. Specifically, for each GP with kernel $\kappa^j$, one can form the parametric function $f_n({\bf z}) = \boldsymbol{\phi}_{n}^{j \top} ({\bf p}_{n}, \mathbf{a}_n) {\boldsymbol{\theta}}_{n}^{j}$, where $\boldsymbol{\phi}_{n}^{j} (\cdot)$ is the {\it deterministic} RF-based feature vector constructed from the samples of the kernel's spectral density and ${\boldsymbol{\theta}}_{n}^{j}$ is the {\it random} parameter vector. Given this parametrization, drawing a sample for $f_n$ boils down to sampling from the posterior $p({\boldsymbol{\theta}}^{j}_n|\mathcal{D}_{n,t})$. Thus, the TS-based AF is implemented as
\begin{subequations}
\begin{align}
  {\bf a}_{n,t+1} &= 
\argmax_{{\bf a}_{n} \in\Acal}
\E_{\tilde{\boldsymbol{\epsilon}}_t}
\left[\tilde{g}({\bf a}_{n}; \tilde{\cal F}_t)\right]
\label{eq:AF}\\
  \tilde{ x}_{n,t} &= \boldsymbol{\phi}_{n}^{j_{n,t} \top} (\tilde{\bf p}_{n,t}, \mathbf{a}_n) \tilde{\boldsymbol{\theta}}_{n,t}^{j_{n,t}} +\tilde{\epsilon}_{n,t}, \label{eq:ts-rollout}\\  \tilde{\boldsymbol{\theta}}_{n,t}^{j_{n,t}} &\sim p({\boldsymbol{\theta}}^{j_{n,t}}_{n,t}|\mathcal{D}_{n,t})  \ \ 
 {j}_{n,t} \sim {\rm Cat}(\mathcal{J}_n,\mathbf{w}_{n,t}),   \label{eq:ts-RF}
\end{align}
\end{subequations}
where the parent values $\tilde{\bf p}_{n,t}$ are obtained
recursively in topological order.
In practice, we set the exogenous noise to zero during acquisition
optimization, which is exact in noiseless settings and approximates
the noise expectation otherwise.

\noindent{\bf Hard interventions.}
Under hard interventions, an action comprises a discrete target set
${\cal I}$ drawn from an admissible family $\mathfrak{I}$, together with
the continuous values ${\bf a}_{\cal I} \in {\cal A}_{\cal I}$ assigned to
its members. The rollout~\eqref{eq:ts-rollout} is modified by clamping the
intervened nodes, that is,
\begin{equation}
    \tilde{x}_{n,t}({\cal I}, {\bf a}_{\cal I}) =
    \begin{cases}
        a_n, & v_n \in {\cal I}, \\[2pt]
        \boldsymbol{\phi}_{n}^{j_{n,t} \top} (\tilde{\bf p}_{n,t}, \mathbf{a}_n) \tilde{\boldsymbol{\theta}}_{n,t}^{j_{n,t}} + \tilde{\epsilon}_{n,t}, &
        v_n \notin {\cal I},
    \end{cases}
    \label{eq:ts-rollout-hard}
\end{equation}
so that propagation effectively takes place over the mutilated graph
$\Gcal_{\overline{\cal I}}$, consistently with the exclusion of clamped
observations from $\Dcal_{n,t}$ discussed in Sec.~\ref{sec:MCBO}. Letting
$\tilde{g}({\cal I}, {\bf a}_{\cal I}; \tilde{\cal F}_t)$ denote the sampled
reward induced by~\eqref{eq:ts-rollout-hard}, selection proceeds by
nested maximization
\begin{equation}
   \{{\cal I}_{t+1}, {\bf a}_{{\cal I}_{t+1},t+1}\}
   = \argmax_{{\cal I} \in \mathfrak{I},
   {\bf a}_{\cal I} \in {\cal A}_{\cal I}}
   \E_{\tilde{\boldsymbol{\epsilon}}_t}
   \left[\tilde{g}\big({\cal I}, {\bf a}_{\cal I};
   \tilde{\cal F}_t\big)\right]
   \label{eq:ts-hard}
\end{equation}
whereby a continuous inner problem is solved per candidate set ${\cal I}$, and the
resulting optima are compared in an outer discrete search. Two remarks
are in order. First, the sampled SCM $\tilde{\cal F}_t$ is drawn
\emph{once} per round and shared across all candidates
in~\eqref{eq:ts-hard}. Second, the cardinality of $\mathfrak{I}$
grows combinatorially with the number of controllable nodes, so
$\mathfrak{I}$ is in practice pruned to a graph-induced family such as the
POMISs of Sec.~\ref{sec:MCBO}, which preserves at least one optimal
intervention while rendering the outer search affordable. Please refer to Algorithm~\ref{alg:egpmcbots} for the full procedure for
single-objective for both interventions.

\begin{algorithm}[t]
\caption{MAKE for Single-Objective CBO}
\label{alg:egpmcbots}
\begin{algorithmic}[1]
\REQUIRE DAG $\Gcal$,  $\{\Acal\}$, kernel dictionary ${\cal K}$, horizon $T$, initial data $\Dcal_0$
\FOR{$t=1,\dots,T$}
  \STATE Obtain the GP mixture posterior for~$f_n$ ($\forall v_n\in {\cal V}$) on $\Dcal_{n,t}$ via \eqref{eq:gp-mixture};
  \IF{Soft Intervention}
    \STATE Sample based on \eqref{eq:ts-rollout}-\eqref{eq:ts-RF};
    \STATE Optimize AF~\eqref{eq:AF} to obtain ${\bf a}_{t+1}$;
    \STATE Intervene with ${\bf a}_{t+1}$ and observe $\{x_{n,t+1}\}_{n=1}^{N}$
    \STATE $\Dcal_{t+1}\leftarrow
   \Dcal_{t}\cup \{({\bf z}_{n,t+1},x_{n,t+1})\}_{n=1}^{N}$
   \ELSE
   \STATE Sample based on \eqref{eq:ts-rollout-hard}
   \STATE Optimize AF~\eqref{eq:ts-hard} to obtain $\{{\cal I}_{t+1}, {\bf a}_{{\cal I}_{t+1},t+1}\}$;
    \STATE Intervene with $\{{\cal I}_{t+1}, {\bf a}_{{\cal I}_{t+1},t+1}\}$ and observe $\{x_{n,t+1}\}_{n=1}^{N}$
    \STATE $\Dcal_{t+1}\leftarrow
   \Dcal_{t}\cup \{({\bf z}_{n,t+1},x_{n,t+1})\}_{v_n\notin{\cal I}_{t+1}}$
   \ENDIF
\ENDFOR
\end{algorithmic}
\end{algorithm}

\section{Bayesian Regret Analysis}
\label{sec:theory}

We analyze the cumulative Bayesian regret of the idealized exact-posterior
version of MAKE in the single-objective soft-intervention setting with
full-network feedback. Thus, every node provides one observation per round.
The action set $\Acal$ is finite, and each node is equipped with a finite
dictionary of fully specified candidate kernels that contains the
data-generating kernel for that node.

For each mechanism $f_n$, suppose that it is drawn from the EGP prior~\eqref{eq:GPM}
\begin{equation}
    j_n^\star
    \sim
    \Cat({\cal J}_n,{\bf w}_{n,0}),
    \qquad
    f_n\mid j_n^\star
    \sim
    \GP(0,\kappa_n^{j_n^\star}),
    \label{eq:egp-prior}
\end{equation}
independently across nodes, where all initial kernel weights are positive.
The exogenous noises are independent
$\Ncal(0,\sigma_{\boldsymbol\epsilon}^2)$ variables, freshly drawn at every
round and independent of the mechanisms and algorithmic randomization.

Let $\abf^\star= \argmax_{\abf\in\Acal}g(\abf;\Fcal)$
denote an optimal intervention under the true structural model. The
cumulative Bayesian regret is
\begin{equation}
    \BR(T)
    :=
    \sum_{t=1}^{T}
    \E\!\left[
        g(\abf^\star;\Fcal)-g(\abf_t;\Fcal)
    \right],
\end{equation}
where the expectation is taken over the prior, the exogenous noise, and the
posterior sampling performed by MAKE.

\subsection{Assumptions}
\label{sec:theory-assumptions}
\begin{assumption}[Normalized kernels and horizon-wise posterior smoothness]
\label{as:smoothness}
The action set $\Acal$ is finite, and
\[
    \kappa_n^j(\zbf,\zbf)\le1,
    \qquad
    \forall n,j,\zbf.
\]
For every finite horizon $T$, there exist deterministic constants
$L_{\mu,T},L_{\sigma,T}<\infty$ such that, simultaneously for all $t\le T$,
nodes $n$, kernels $j$, and inputs $\zbf,\zbf'$, almost surely,
\begin{align*}
    |\mu_{n,t-1}^j(\zbf)-\mu_{n,t-1}^j(\zbf')|
    &\le
    L_{\mu,T}\|\zbf-\zbf'\|,\\
    |\sig_{n,t-1}^j(\zbf)-\sig_{n,t-1}^j(\zbf')|
    &\le
    L_{\sigma,T}\|\zbf-\zbf'\|.
\end{align*}
\end{assumption}

Assumption~\ref{as:smoothness} provides horizon-wise posterior stability,
allowing local mechanism errors to be propagated through the fixed DAG.

\begin{assumption}[Maximum information gain]
\label{as:mig}
For every node $n$ and kernel $j$,
\[
    \gamma_{n,t}^j
    \le
    C_{\gamma,n}t^{c_n}\log^{q_n}(t+1),
    \qquad
    0\le c_n<1,\quad q_n\ge0,
\]
where $C_{\gamma,n}$, $c_n$ and $q_n$ do not depend on $t$ or $j$.
\end{assumption}

\begin{assumption}[Horizon-wise cross-kernel posterior-mean stability]
\label{as:spread}
For every node $n$ and finite horizon $T$, there exists a deterministic
constant $D_{n,T}<\infty$ such that, simultaneously for all $t\le T$, kernels
$j$, and inputs $\zbf$, almost surely,
\[
    \left|
        \mu_{n,t-1}^j(\zbf)
        -
        \bar\mu_{n,t-1}(\zbf)
    \right|
    \le
    D_{n,T},
\]
where  $\bar\mu_{n,t-1}(\zbf)
    :=
    \sum_{j=1}^{J_n}
    w_{n,t-1}^j\mu_{n,t-1}^j(\zbf)$ is the posterior mean for the GP mixture.

\end{assumption}

Assumption~\ref{as:spread} bounds the instantaneous disagreement among the
candidate posterior means, while its cumulative contribution is controlled
by the finite entropy budget of the latent kernel index.

\subsection{Main result}
\label{sec:main-result}

The supporting lemmas and complete proof are given in the appendix. Below we
present the main Bayesian regret guarantee for MAKE.

\begin{theorem}[Bayesian regret of MAKE]
\label{thm:main}
Under Assumptions~\ref{as:smoothness}--\ref{as:spread}, let $L_{\cal G}$ denote the longest directed path length ending at the reward node and define $\Delta_{\cal G}:= \max\{1,\max_n|\pa(n)|\}$, the Bayesian cumulative regret for MAKE in the soft-intervention setting is upper bounded by
\begin{align}
   & \BR(T)
    \le
    \Gamma_{\cal G}(T)
    \sum_{n=1}^{N}
    \Bigg[
        \big(b_T\sqrt{J_n}+1\big)G_n(T)
        \label{eq:main-bound}\\
    &\hspace{4mm}
        +2\sqrt{2v_{n,T}J_nT\log J_n}
    \Bigg]+
    \sqrt{2}\,N\Gamma_{\cal G}(T)(1+b_T). \nonumber
\end{align}
where $ b_t:=\left(4\log|\Acal|+2\log(2N)+8\log(1+t) \right)^{1/2}$,
   $ G_n(T)
    :=
    \left[
        \frac{
            2C_{\gamma,n}T^{1+c_n}\log^{q_n}(T+1)
        }{
            \log(1+\sigma_{\boldsymbol\epsilon}^{-2})
        }
    \right]^{1/2}$, 
    $\Gamma_{\cal G}(T)
    :=
    \Delta_{\cal G}^{L_{\cal G}}
    \big(
        1+L_{\mu,T}+b_TL_{\sigma,T}
    \big)^{L_{\cal G}}$, and $v_{n,T}
    :=
    1+\sigma_{\boldsymbol\epsilon}^{2}+D_{n,T}^{2}$.

For $J_n=1$, the corresponding cross-kernel term is understood as zero.
\end{theorem}

\begin{corollary}[Sublinear Bayesian regret]
\label{cor:sublinear}
For a fixed DAG, suppose $L_{\mu,T}$, $L_{\sigma,T}$, and $D_{n,T}$ grow at
most polylogarithmically in $T$. Then
\[
    \BR(T)
    =
    \widetilde O\!\left(
        \Delta_{\cal G}^{L_{\cal G}}
        \sum_{n=1}^{N}
        \sqrt{J_n}\,T^{(1+c_n)/2}
    \right).
\]
Thus, $\BR(T)/T\to0$ whenever $c_n<1$ for every node.
\end{corollary}

The appendix establishes this result through posterior matching, an
optimistic bridge construction, propagation of local errors through the DAG,
and information-theoretic control of cross-kernel posterior disagreement.

\section{Extension to Multiple Objectives}
\label{sec:multi}
Practical causal decision-making problems typically involve multiple criteria. For example a treatment policy must weigh efficacy against toxicity, and a production
line must trade yield off against cost. In standard MOBO, statistical dependence among expensive objectives
can also be modeled explicitly rather than treating the objectives as
independent~\citep{shah2016pareto}. Accordingly, this section extends
MAKE to the multi-objective (MO) setting, where $K$ possibly conflicting
target variables are to be optimized at once, whose corresponding nodes are collected in ${\cal V}_Y:=\{v_{n_1},\ldots, v_{n_K}\} ({\cal V}_Y\subset {\cal V})$. This is a generalization of the single-objective case where ${\cal V}_Y= \{v_N\}$.
Given a candidate SCM ${\cal F}$ and an action $\abf \in \Acal$,
performance is assessed through the expected objective vector
\begin{equation}
    \boldsymbol{g}\big(\abf; {\cal F}\big) := \Big[g_1(\abf; {\cal F}),
    \ldots, g_K(\abf; {\cal F}) \Big]^\top ,
    \label{eq:mo-objective}
\end{equation}
where each objective $g_k$ is constructed from $\cal F$ as in~\eqref{eq:obs}. 

In this context, the goal is not to find a single best solution ${\bf a}^*$, but instead a so-termed Pareto set ${\cal A}^\star := \{\mathbf{a}^\star \in \mathcal{A} : \nexists\, \mathbf{a} \in \mathcal{A}\ \text{s.t.}\ \boldsymbol{g}(\abf; {\cal F}) \succ \boldsymbol{g}(\abf^\star; {\cal F})\}$,  formed under the Pareto dominance relation $\succ$. Specifically, $\abf$ is said to
\emph{dominate} $\abf'$ (i.e., $\boldsymbol{g}(\abf; {\cal F}) \succ
\boldsymbol{g}(\abf'; {\cal F})$) if $g_k(\abf; {\cal F}) \ge
g_k(\abf'; {\cal F})$ for all $k = 1, \ldots, K$, with strict inequality
for at least one $k$. This  induces the Pareto front (PF) $\mathcal{P}^\star := \{\boldsymbol{g}\big(\abf^\star; {\cal F}\big) : {\bf a}^\star \in \mathcal{A}^\star\}$ in objective space, which, along with  a reference point ${\bf r}$, yields the hypervolume (HV), which is a commonly used performance metric for MOBO~\citep{emmerich2006single,zitzler1999hv}.

Next, we will present the MO-MAKE framework with the proposed mechanism-adaptive GP mixture surrogate. 
Soft interventions are treated
first, after which hard interventions are accommodated.

\subsection{TS-based HV improvement (HVI)}
\label{sec:multi-acquisition}
MO-MAKE retains the node-wise ensemble surrogate of
Sec.~\ref{sec:method}: each mechanism $f_n$ carries its own GP
mixture posterior~\eqref{eq:gp-mixture}, updated solely from the
observations accrued at $v_n$, and the objective vector is obtained by
composing these node-level models along $\Gcal$. Notably, the surrogate is
thus unaffected by the number of objectives; only the acquisition step
must be revised.

Per iteration $t$, $S$ SCMs are drawn as in~\eqref{eq:ts-sample}
based on the RF approximation and held fixed throughout the decision
step. For each sampled SCM $\tilde{\cal F}_t$,
propagating the rollout~\eqref{eq:ts-rollout} and averaging over
the exogenous noise yields the expected objective
$g_k ({\bf a}; \tilde{\cal F}_t)$ for any $\abf \in \Acal$
and objective ${k}$. Specifically, let ${\cal P}_t$ denote the PF at iteration $t$, which is the nondominated set of objective vectors observed up
to round $t$, computed as
\begin{align}
    &\mathcal{P}_t:=\{\mathbf{y}_i \!\in \!\{\mathbf{y}_1, \ldots, \mathbf{y}_t\} \!:\! \nexists \mathbf{y}_j \!\in\! \{\mathbf{y}_1, \ldots, \mathbf{y}_t\} \text{ s.t. } \mathbf{y}_j \succ \mathbf{y}_i\}
    \label{eq:pareto frontier}
\end{align}
With HVI improvement after new query point given by $\HVI\big({\boldsymbol{g}}({\bf a}; {\cal F}) \,|\, {\cal P}_t, {\bf r}\big) := \HV\big({\cal P}_t \cup
    \{{\boldsymbol{g}}({\bf a}; {\cal F})\}; \rbf\big) - \HV\big({\cal P}_t; \rbf\big)$, we will adopt the (E) expected HVI as the AF~\citep{emmerich2011hypervolume}
\begin{align}
    \alpha^{\rm EHVI}_t\big(\abf\big) &:= \mathbb{E}[\HVI\big({\boldsymbol{g}}({\bf a}; {\cal F}) \,|\, {\cal P}_t, {\bf r}\big)]\nonumber\\
    &\approx \frac{1}{S}\sum_{s=1}^S \HVI\big({\boldsymbol{g}}({\bf a}; \tilde{\cal F}_t^{(s)}) \,|\, {\cal P}_t, {\bf r}\big),
    \label{eq:mo-af}
\end{align}
where the expectation is approximated via $S$ posterior samples $\{\tilde{\cal F}_t^{(s)}\}_{s=1}^S$, which are drawn by propagating the causal graph as in ~\eqref{eq:ts-rollout} . For
fixed ${\cal P}_t$ and $\rbf$, the map ${\bf y} \mapsto \HVI({\bf y} | {\cal
P}_t, \rbf)$ admits a box-decomposition representation that is piecewise
differentiable, whence gradients with respect to $\abf$ follow almost
everywhere by the chain rule through the RF-based
rollout~\eqref{eq:ts-rollout}, and gradient-based solvers apply as in the
scalar case. Thus, under soft interventions the round reduces to the single
continuous problem $\abf_{t+1} = \argmax_{\abf \in \Acal} \alpha^{\rm EHVI}_t(\abf)$. We can easily generalize to batch processing by employing qNEHVI based AF~\cite{daulton2021qnehvi}.

\subsection{Hard interventions}
\label{sec:multi-hard}
Under hard interventions, the action splits into a discrete target set
${\cal I}$ drawn from an admissible family $\mathfrak{I} \subseteq
2^{{\cal X}}$, together with the continuous values $\abf_{\cal I} \in
{\cal A}_{\cal I}$ clamped onto its members. The objective
vector~\eqref{eq:mo-objective} accordingly specializes to
${\boldsymbol{g}}({\cal I}, \abf_{\cal I}; \tilde{\cal F})$, whose $k$th
entry is $\E_{\boldsymbol{\epsilon}}[y_k | \tilde{\cal F}, 
\mathrm{do}(\xbf_{\cal I} = \abf_{\cal I})]$, obtained by replacing the
rollout~\eqref{eq:ts-rollout} with its clamped
counterpart~\eqref{eq:ts-rollout-hard}, that is, by propagating over the
mutilated graph $\Gcal_{\overline{\cal I}}$. The maximization becomes nested as
\begin{equation}
   \{{\cal I}_{t+1}, {\bf a}_{{\cal I}_{t+1},t+1}\} = \argmax_{{\cal I} \in \mathfrak{I}, {\bf a}_{\cal I} \in {\cal A}_{\cal
    I}} \alpha^{\rm EHVI}_t({\cal I}, \abf_{\cal I})
    \label{eq:mo-selection}
\end{equation}
where the inner continuous problems inherit the differentiability
established above, and the outer comparison ranges over the candidate search sets $\mathfrak{I}$. As in the scalar case, the sampled SCMs are shared across
all candidates in~\eqref{eq:mo-selection}.

\smallskip
\noindent{\bf Possibly Pareto-optimal MIS (PPOMIS).}
The pruning of search sets in the single-objective case carries over to the multi-objective
setting, with the reward $y$ replaced by the objective vector $\Ybf$. The
notion of a MIS is unchanged -- ${\cal I}$ is an MIS
iff ${\cal I} \subseteq {\rm an}(\Ybf)_{\Gcal_{\overline{\cal I}}}$, so
that every intervened node retains a directed path to some objective node
once its incoming edges are severed~\citep[Prop.~4.2]{bhatija2025mocbo}.
What changes is the optimality criterion: an MIS is \emph{possibly
Pareto-optimal} if, for at least one SCM conforming to $\Gcal$, it admits
a Pareto-optimal intervention whose outcome no other MIS attains, the
collection of such sets being denoted $\mathbb{O}_{\Gcal, \Ybf}$. As in the
scalar case, membership is decided by the graph alone, through the
\emph{interventional border} ${\rm IB}(\Gcal_{\overline{\cal I}}, \Ybf)$,
i.e., the parental frontier of the minimal region around $\Ybf$ governed
by unobserved confounders: ${\cal I} \in \mathbb{O}_{\Gcal, \Ybf}$ iff
${\rm IB}(\Gcal_{\overline{\cal I}}, \Ybf) = {\cal I}$
\citep[Thm.~4.8]{bhatija2025mocbo}. Crucially, restricting the search to
$\mathfrak{I}:= \mathbb{O}_{\Gcal, \Ybf}$ preserves the \emph{entire} causal
PF, not merely a single optimum~\citep[Prop.~4.10]{bhatija2025mocbo};
MO-MAKE thus constrains the search space to the PPOMIS.


\smallskip
\noindent{\bf Remark} (Novelty wrt previous works).
Three distinctions from the state-of-the-art MO-CBO
approach~\citep{bhatija2025mocbo} are worth stressing. First, the latter
is confined to hard interventions, whereas the action-augmented
formulation here renders soft interventions the default
and hard ones a special case. Second, and more consequentially, MO-CBO
decomposes the problem into one local task per target set, fitting an
independent surrogate to each intervention--outcome map and hence $|\mathfrak{I}| \cdot K$ surrogates in total; being model-free, these share no
statistical strength, so an intervention on one target set is
uninformative about the rest. By contrast, the node-wise mechanisms of
MO-MAKE are learned once and reused across every candidate
in~\eqref{eq:mo-selection}, whereby every intervention refines the
evaluation of all target sets at once. Third, since the sampled objective
vectors originate from a common SCM $\tilde{\cal F}_t$, they are directly
comparable across target sets, and the raw HVI~\eqref{eq:mo-af} suffices for
the outer comparison; no normalization relative to per-set PFs
is called for.

\begin{table*}[t]
\centering
\caption{Final best expected reward.
$\dagger$ indicate that MAKE performs
significantly better than the corresponding baseline, according to paired two-sided Wilcoxon
signed-rank tests with Holm correction per benchmark
(adjusted $p<0.05$).}
\begin{tabular}{lcccccc}
\hline
Method & ToyGraph & PSAGraph & Ackley
& Dropwave & Rosenbrock & Alpine2 \\
\hline

MAKE
& \bestmeanstd{2.162}{0.027}
& \bestmeanstd{-5.152}{0.001}
& \bestmeanstd{-0.004}{0.001}
& \meanstd{0.945}{0.024}
& \meanstd{-0.045}{0.023}
& \bestmeanstd{381.143}{0.004} \\

EIFN
& \meanstd{2.127}{0.095}
& \meanstd{-5.188$^\dagger$}{0.061}
& \meanstd{-0.010$^\dagger$}{0.007}
& \meanstd{0.894}{0.114}
& \bestmeanstd{-0.039}{0.028}
& \meanstd{350.971}{63.606} \\

EICBO
& \meanstd{2.042$^\dagger$}{0.149}
& \bestmeanstd{-5.152}{0.000}
& -- & -- & -- & -- \\

GP-UCB
& \meanstd{1.612$^\dagger$}{0.235}
& \meanstd{-5.369$^\dagger$}{0.134}
& \meanstd{-0.840$^\dagger$}{1.318}
& \meanstd{0.686$^\dagger$}{0.216}
& \meanstd{-1.740$^\dagger$}{1.129}
& \meanstd{114.177$^\dagger$}{78.311} \\

MCBO
& \meanstd{1.783$^\dagger$}{0.364}
& \bestmeanstd{-5.152}{0.001}
& \meanstd{-0.133}{0.576}
& \bestmeanstd{0.946}{0.046}
& \meanstd{-0.380}{0.460}
& \meanstd{381.142}{0.007} \\

\hline
\end{tabular}
\label{tab:reward-best}
\end{table*}

\begin{figure*}[t]
  \centering
  \includegraphics[width=0.99\textwidth]{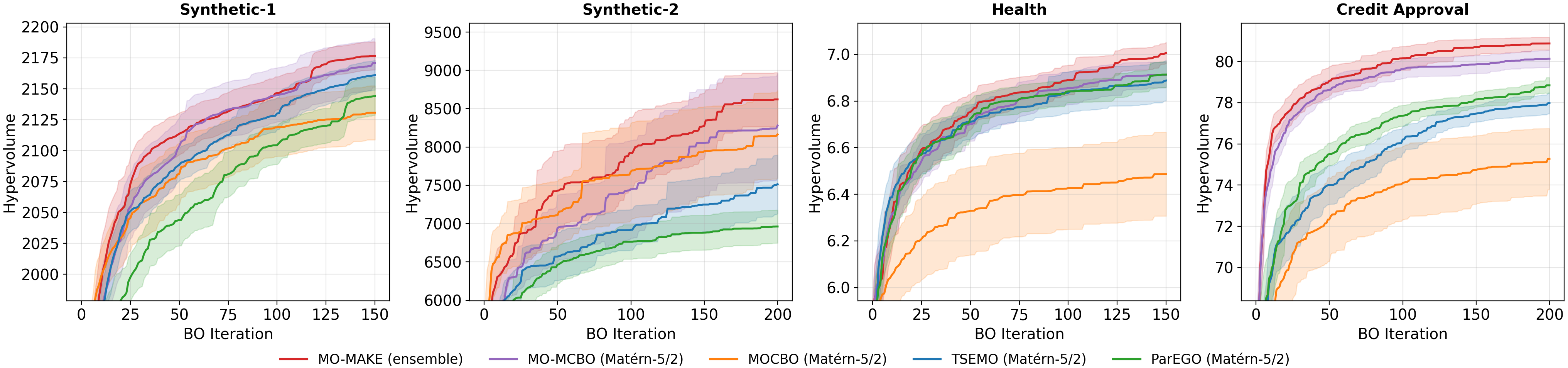}
    \caption{HV versus the number of BO iterations on four MO benchmarks}
  \label{fig:hv-4panel}
\end{figure*}

\section{Experiments}
\label{sec:exp}
We evaluate MAKE across two objective settings and two intervention
regimes. The single-objective experiments contain two causal benchmarks
with hard interventions and four function-network benchmarks with soft
interventions. The multi-objective experiments contain four causal
benchmarks, all of which use hard interventions.

\subsection{Single-objective tests}

\noindent{\bf Metric.}
We evaluate optimization performance
using the best expected reward found up to iteration $t$, defined as
  $R_t^{\mathrm{best}}
  = \max_{1\leq \tau\leq t} g({\bf a}_\tau;{\cal F})$, as well as the average expected reward (in Appendix~\ref{app:avg-reward}), defined as
$ R_t^{\mathrm{avg}}:=\frac{1}{t}\sum_{\tau=1}^{t}g({\bf a}_\tau;{\cal F})$,
which complements the incumbent-focused metric above by aggregating the
full optimization trajectory rather than only its running maximum.

\smallskip
\noindent{\bf Benchmarks and baselines.}
The hard-intervention experiments use \textsc{ToyGraph} and
\textsc{PSAGraph} from \citet{aglietti2020cbo}. The soft-intervention
experiments use the \textsc{Ackley}, \textsc{Dropwave},
\textsc{Rosenbrock}, and \textsc{Alpine2} function networks from
\citet{astudillo2021bofn}. We compare MAKE with
MCBO~\citep{sussex2023mcbo}, EIFN~\citep{astudillo2021bofn},
EICBO~\citep{aglietti2020cbo}, and GP-UCB~\citep{srinivas2010}.
EICBO is evaluated on the two hard-intervention causal benchmarks and all methods observe the full network after each intervention.
The results are averaged over 20 random seeds. We restrict every baseline to the single kernel reported in
its own original paper: RBF for EICBO, whose causal Gaussian process is
defined with an RBF kernel in \citet{aglietti2020cbo}, and Mat\'ern-5/2
for EIFN, GP-UCB, and MCBO, matching the original hyperparameters that
MCBO carries over from \citet{astudillo2021bofn}. MAKE draws from the
same three-kernel dictionary internally through its ensemble and
requires no such selection.

\smallskip

\noindent{\bf Results.}
As shown in Table~\ref{tab:reward-best} and
Figure~\ref{fig:best-reward-6panel} (in the Appendix),
MAKE achieves competitive final mean performance across
all six benchmarks, with 10 statistically significant wins
and no significant losses against the baselines.
Two further patterns are worth highlighting. First, MAKE
attains these results with markedly smaller run-to-run
variance than the fixed-kernel baselines, 
indicating that averaging over the kernel dictionary
hedges against the risk of committing to a mis-specified
kernel. Second, MAKE achieves competitive or superior
performance against baselines using the kernels reported
in their original papers, without requiring the UCB
confidence parameter. Moreover, MAKE achieves shorter
wall-clock runtime than MCBO on all six benchmarks
(see Table~\ref{tab:runtime-so} in the Appendix).

\subsection{Multi-objective tests}

\noindent{\bf Metric.}
We evaluate the quality of the discovered Pareto front using HV with a fixed reference point. A larger HV indicates a better
approximation to the PF.

\smallskip
\noindent{\bf Benchmarks and baselines.}
We evaluate the methods on \textsc{Synthetic-1},
\textsc{Synthetic-2}, \textsc{Health}, and
\textsc{Credit Approval}. All four benchmarks use hard interventions,
and the candidate intervention sets are restricted to the possibly optimal minimal intervention sets.  We compare MO-MAKE with
MO-MCBO, MOCBO~\citep{bhatija2025mocbo},
TSEMO~\citep{bradford2018tsemo}, and ParEGO~\citep{knowles2006parego}.
MO-MCBO is the single-kernel model-based multi-objective extension of
MCBO~\cite{sussex2023mcbo}. It places one GP on each structural mechanism, propagates the
node-wise posterior models through the causal graph to obtain predictions
for all objective nodes, and selects interventions using expected
hypervolume improvement. In contrast, MO-MAKE maintains an ensemble
of GPs at each node along with TS described
in Section~\ref{sec:multi}. As in the single-objective setting, every
fixed-kernel baseline is restricted to the single kernel used by
default in its own original implementation, which is Mat\'ern-5/2 for
MO-MCBO, MOCBO, TSEMO, and ParEGO alike. All the methods are evaluated over 20 random
seeds.

\smallskip

\noindent{\bf Results.}
As shown in Figure~\ref{fig:hv-4panel} and
Table~\ref{tab:hv-all} (in the Appendix), MO-MAKE
achieves the highest final mean hypervolume on all four
benchmarks. The advantage is most pronounced on two
benchmarks: on Synthetic-2, MO-MAKE not only raises
the mean hypervolume over MO-MCBO ($8620.95$ versus
$8280.15$) but also reduces its standard deviation by
nearly half ($698.90$ versus $1358.39$), and on Credit
Approval it leads every method ($80.87$ versus $80.13$
for the strongest baseline). MO-MAKE achieves
statistically significant improvements over MO-MCBO,
MOCBO, TSEMO, and ParEGO on two, three, three, and four
benchmarks, respectively. These results suggest the
benefits of combining causal structure with per-node
kernel adaptivity.

\subsection{Ablations}
Due to space limitation, we reserve the ablation study for the appendix. The main comparisons will
isolate: (i)  adaptive ensemble weights against fixed uniform ensemble weights, measuring the benefit of adaptive kernel weighting (see Table~\ref{tab:kernel-weight-ablation-so} and~\ref{tab:kernel-weight-ablation-mo} in Appendix~\ref{app:extra-exp}); (ii) POMIS pruning
against optimization over all intervention sets (see Fig~\ref{fig:expset-ablation} in Appendix~\ref{app:expset-ablation}); (iii) per-node independent
kernel selection against a single kernel drawn once for the whole graph,
isolating whether that independence itself contributes beyond adaptive
weighting (see Table~\ref{tab:per-node-kernel-ablation} in Appendix~\ref{app:per-node-ablation}). Also, the appendix will report kernel-weight trajectories (see Fig~\ref{fig:kw-so-overview} and Fig~\ref{fig:kw-mo-overview} in Appendix~\ref{app:kernel-traj}), and the single-objective average expected reward (see Fig~\ref{fig:avg-reward-6panel} in Appendix~\ref{app:avg-reward}). The sensitivity to the kernel dictionary is examined in
Appendix~\ref{app:dictionary-ablation}. We further isolate the effects of adaptive kernel selection
and TS through controlled comparisons with fixed-kernel and
argmax-based selection strategies
(Table~\ref{tab:kernel-selection-ablation}) and with UCB
using the same ensemble surrogate
(Table~\ref{tab:acquisition-ablation}).

\section{Conclusion}
\label{sec:conc}

MAKE incorporates mechanism-wise kernel uncertainty into MCBO. It maintains a GP ensemble at each node, updates the
posterior support assigned to the candidate kernels, and propagates a jointly
sampled structural model to select interventions by TS. Its
multi-objective extension, MO-MAKE, combines the same posterior construction
with graph-based intervention-set pruning and HVI. For the
single-objective setting, our regret analysis uses predictive information about
the latent kernel index to control disagreement across kernel-specific
posteriors. Extensive empirical results show consistent performance across causal and function-network benchmarks on single and multiple objectives. Future work will focus on scalable TS for larger causal graphs, adaptive construction of the kernel
dictionary, learning under partially observed mechanisms, and integration with
causal structure learning when the graph is incomplete or uncertain.

\section*{Acknowledgments}
H. Zhang and Q. Lu are supported by NSF \#2340049.

Generative AI tools were used to assist with language editing and
manuscript organization.

\bibliography{aaai2027}


\clearpage
\appendix

\section{Random feature (RF) approximation for GP}
\label{app:rf}
The random feature (RF) approximation starts with a standardized shift-invariant kernel, that is,
$\bar{\kappa}(\mathbf{x}, \mathbf{x}') = \bar{\kappa}(\mathbf{x}-\mathbf{x}')$~\cite{rahimi2008random}. Bochner's theorem allows one to express any continuous $\bar{\kappa}$ as the inverse Fourier transform of a spectral density $\pi_{\bar{\kappa}}(\mathbf{v})$, expressed as~\cite{rudin1990fourier}
\begin{align}
	\bar{\kappa}(\mathbf{x}-\mathbf{x}') = \int \pi_{\bar{\kappa}} (\mathbf{v}) e^{\mathrm{i}\mathbf{v}^\top (\mathbf{x} - \mathbf{x}')} d\mathbf{v}:= \mathbb{E}_{\pi_{\bar{\kappa}}} \left[e^{\mathrm{i}\mathbf{v}^\top (\mathbf{x} - \mathbf{x}')} \right] \nonumber
\end{align}
where the expectation in the last equality follows since $\bar{\kappa}(\mathbf{0})=\int \pi_{\bar{\kappa}}(\mathbf{v})d \mathbf{v}=1$, thus allowing one to view $\pi_{\bar{\kappa}}$ as a pdf. For instance, if $\bar{\kappa}(\mathbf{x},\mathbf{x}') = \exp(-\|\mathbf{x}- \mathbf{x}'\|^2)$, the spectral density $\pi_{\bar{\kappa}}(\mathbf{v})$ is then a standard Gaussian pdf.

Since $\bar{\kappa}$ is real, the expectation  $\mathbb{E}_{\pi_{\bar{\kappa}}}$ can be rewritten as $\mathbb{E}_{\pi_{\bar{\kappa}}} \left[\cos(\mathbf{v}^\top (\mathbf{x} - \mathbf{x}'))\right]$, which,
upon drawing a sufficient number $\nrf$ of  independent and identically distributed (i.i.d.) samples $\{\mathbf{v}_j \}_{j = 1}^{\nrf}$ from $\pi_{\bar{\kappa}} (\mathbf{v})$, can be approximated by
\begin{align}
	\check{\bar{\kappa}} (\mathbf{x}, \mathbf{x}'):= \frac{1}{\nrf} \sum_{j = 1}^{\nrf} \cos  \left(\mathbf{v}_j^\top (\mathbf{x} - \mathbf{x}') \right) \;. \label{kern_est}
\end{align}
Define the $2\nrf\!\times\! 1$ RF vector as~\cite{quia2010sparse}
\begin{align}
	&\bbphi_{\mathbf{v}} (\mathbf{x}) \label{eq:phi_x} \\
    &=\! \frac{1}{\sqrt{\nrf}}\!\left[\sin(\mathbf{v}_1^\top \mathbf{x}), \cos(\mathbf{v}_1^\top \mathbf{x}), \ldots, \sin(\mathbf{v}_{\nrf}^\top \mathbf{x}), \cos(\mathbf{v}_{\nrf}^\top \mathbf{x})\right]^{\top}  \nonumber
\end{align}
and use it to rewrite $\check{\bar{\kappa}}$ in \eqref{kern_est} as
$\check{\bar{\kappa}}(\mathbf{x}, \mathbf{x}') = \bbphi_{\mathbf{v}}^{\top} (\mathbf{x})\bbphi_{\mathbf{v}}(\mathbf{x}')
$. This allows approximating the nonparametric GP prior with $\kappa = \sigma_\theta^2\bar{\kappa}$ by the linear parametric one as
\begin{align}
	{\check f} (\mathbf{x}) =  \bbphi_{\mathbf{v}}^\top (\mathbf{x}) \bbtheta, \quad \bbtheta\sim \mathcal{N}(\bbtheta; \mathbf{0}_{2\nrf}, \sigma_\theta^2\mathbf{I}_{2\nrf})\;. \label{eq:f_check}
\end{align}
Henceforth, the function posterior pdf can be captured by $p(\bbtheta|\mathcal{D}_t) = \mathcal{N}(\bbtheta; \hat{\bbtheta}_t, \bbSig_t)$, where the first two moments are given by ($\bbPhi_t:=\left[\bbphi_{\mathbf{v}}(\mathbf{x}_1), \ldots, \bbphi_{\mathbf{v}}(\mathbf{x}_t) \right]^\top$)
\begin{subequations}
\begin{align}
\hat{\bbtheta}_t & = \left( \bbPhi_t^{\top} \bbPhi_t+ \frac{\sigma_{\boldsymbol\epsilon}^2}{\sigma_\theta^2}\mathbf{I}_{2\nrf} \right)^{-1}\!\!\!\! \bbPhi_t^\top \mathbf{y}_t  \\
\bbSig_t & = \left(\!\!\frac{\bbPhi_t^{\top} \bbPhi_t}{\sigma_{\boldsymbol\epsilon}^2} \!+\!  \frac{\mathbf{I}_{2\nrf}}{\sigma_\theta^2} \!\!\right)^{-1} \;.
\end{align}\label{eq:batch_parameter}
\end{subequations}


\begin{algorithm}[t]
\caption{MO-MAKE for MO-CBO}
\label{alg:egpmocbots}
\begin{algorithmic}[1]
\REQUIRE DAG $\Gcal$, objective nodes ${\cal V}_Y$, admissible intervention family $\mathfrak{I}$, reference point $\rbf$, kernel dictionary ${\cal K}$, horizon $T$, initial data $\Dcal_0$
\FOR{$t=1,\dots,T$}
    \STATE Obtain the GP mixture posterior for $f_n$ ($\forall v_n\in{\cal V}$) on $\Dcal_{n,t}$ via \eqref{eq:gp-mixture};
    \IF{Soft Intervention}
        \STATE Sample based on \eqref{eq:ts-rollout}-\eqref{eq:ts-RF};
        \STATE Optimize AF~\eqref{eq:mo-af} to obtain ${\bf a}_{t+1}$;
        \STATE Intervene with ${\bf a}_{t+1}$ and observe $\{x_{n,t+1}\}_{n=1}^{N}$;
        \STATE
        $\Dcal_{t+1}\leftarrow
        \Dcal_t\cup
        \{({\bf z}_{n,t+1},x_{n,t+1})\}_{n=1}^{N}$;
    \ELSE
        \STATE Sample based on \eqref{eq:ts-rollout-hard};
        \STATE Optimize AF~\eqref{eq:mo-selection} to obtain
        $\{{\cal I}_{t+1},{\bf a}_{{\cal I}_{t+1},t+1}\}$;
        \STATE Intervene with
        $\{{\cal I}_{t+1},{\bf a}_{{\cal I}_{t+1},t+1}\}$
        and observe $\{x_{n,t+1}\}_{n=1}^{N}$;
        \STATE
        $\Dcal_{t+1}\leftarrow
        \Dcal_t\cup
        \{({\bf z}_{n,t+1},x_{n,t+1})\}_{v_n\notin{\cal I}_{t+1}}$;
    \ENDIF
\ENDFOR
\end{algorithmic}
\end{algorithm}

\section{Proofs of the Theoretical Results}
\label{app:optimistic-lemmas}

This section collects the proof-specific construction and proofs for Theorem~1 and Corollary~1.  Throughout the appendix, let $\Dcal_{t-1}:=\{\Dcal_{n,t-1}\}_{n=1}^{N}$
and let $\Hcal_{t-1}:=\sigma(\Dcal_{t-1},\xi_{1:t-1})$
denote the information available immediately before the round-$t$ posterior
draw, where $\xi_{1:t-1}$ contains the past algorithmic randomization.  Each
fresh random seed is conditionally independent of $(\jstar,\Fcal)$ given
$\Hcal_{t-1}$.

Fix a measurable optimizer map $\alpha$ such that
  $\alpha({\Fcal})
  \in
  \argmax_{\abf\in\Acal}g(\abf;{
  \Fcal
  })$ for every SCM $\Fcal$.  Since $\Acal$ is finite, a fixed deterministic
tie-breaking rule makes $\alpha$ measurable.  We write $
  \abf^\star:=\alpha(\Fcal),
  $ and $
  \abf_t:=\alpha(\tilde{\Fcal}_t).
$ For later use, define
$
\Theta_t
:=
\sigma\!\left(
\Hcal_{t-1},
\jt,
\tilde{\Fcal}_t,
\Fcal
\right).
$

\subsection{Bridge construction and regret decomposition}
\label{app:bridge-decomposition}

Fix a finite horizon $T$. For each $t\le T$, define
\[
b_t
:=
\left(
4\log|\Acal|
+2\log(2N)
+8\log(1+t)
\right)^{1/2}.
\] For a kernel assignment $\jj:=[j_1,\ldots,j_N]^\top$, define
\begin{equation*}
\begin{aligned}
 f_{n,t}^{\jj,\eta}(\zbf)
 &:={}
 \mu_{n,t-1}^{j_n}(\zbf)
 +b_t\sig_{n,t-1}^{j_n}(\zbf)\eta_n(\zbf),\\
 &\hspace{19mm}\eta_n(\zbf)\in[-1,1].
\end{aligned}
\end{equation*}
Let $\mathfrak E$ be the class of Borel measurable selector collections
$\eta=(\eta_1,\ldots,\eta_N)$ with values in $[-1,1]$.  The propagated bridge
value is
\begin{equation*}
 U_t^{\jj}(\abf)
 :=
 \sup_{\eta\in\mathfrak E}
 g\!\left(
   \abf;
   \{f_{n,t}^{\jj,\eta}\}_{n=1}^{N}
 \right).
\end{equation*}
The supremum is interpreted through its measurable envelope.  The finite
action and kernel sets ensure that all conditional expectations below are well
defined.  This bridge is used only in the proof.  MAKE itself selects actions
by posterior sampling.

For a fixed action $\abf$, let $\zbf_n^{\abf}(\omega)$ be the input reaching
node $n$ in a fresh-noise rollout of the true SCM.  We suppress the explicit dependence on $\omega$ below when no ambiguity arises. Set
$
  Y^{\abf}:=f_N(\zbf_N^{\abf})
$
and
$
  g(\abf;\Fcal)=\E_\omega[Y^{\abf}].
$ Throughout the theoretical analysis, $g(\abf;\Fcal)$ denotes the expected reward obtained by averaging over the exogenous noises for a fixed action and SCM.
For a bridge model $\widehat{
\Fcal
}$, let $\widehat Y^{\abf}$ be its terminal
mechanism value under the same fresh-noise vector.  This coupling isolates the
discrepancy caused by the structural mechanisms.

For later use, define the horizon-wise graph amplification factor
\[
\Gamma_{\cal G}(T)
:=
\Delta_{\cal G}^{L_{\cal G}}
\big(
1+L_{\mu,T}+b_TL_{\sigma,T}
\big)^{L_{\cal G}}.
\]
By Assumption~\ref{as:smoothness} and the monotonicity of $b_t$,
this factor uniformly controls the graph propagation at every round
$t\le T$.

At round $t$, write the instantaneous regret as
\begin{align}
 r_t
 &:={}
 g(\abf^\star;\Fcal)-g(\abf_t;\Fcal)
 \nonumber\\
 &=
 \underbrace{
   g(\abf^\star;\Fcal)
   -U_t^{\jstar}(\abf^\star)
 }_{({\rm I})_t}+
 \underbrace{
   U_t^{\jstar}(\abf^\star)
   -U_t^{\jt}(\abf_t)
 }_{({\rm II})_t}
 \nonumber\\[-1mm]
 &\quad+
 \underbrace{
   U_t^{\jt}(\abf_t)
   -g(\abf_t;\Fcal)
 }_{({\rm III})_t}.
 \label{eq:regret-decomposition}
\end{align}
The middle term vanishes in expectation by posterior matching.  The first term
is controlled by projecting the true mechanisms into the bridge bands and
integrating the resulting Gaussian tail.  The third term is reduced to local
posterior widths and posterior-mean errors through graph propagation.

\subsection{Proof of Theorem 1}
\label{app:main-regret-proof}

\begin{proof}[Proof of Theorem~\ref{thm:main}]
Start from the decomposition~\eqref{eq:regret-decomposition}.  By
Lemma~\ref{lem:posterior-matching},
\[
  \E[({\rm II})_t]=0
\]
for every round.  Since $x\le x_+$ for every real $x$,
\begin{equation}
 \BR(T)
 \le
 \sum_{t=1}^{T}\E[((\mathrm I)_t)_+]
 +
 \sum_{t=1}^{T}\E[((\mathrm{III})_t)_+].
 \label{eq:two-regret-terms}
\end{equation}
Lemma~\ref{lem:optimism} gives
\begin{equation*}
\begin{aligned}
 \sum_{t=1}^{T}\E[((\mathrm I)_t)_+]
 &\le
 \sqrt{2}\,N\Gamma_{\cal G}(T)(1+b_T).
\end{aligned}
\end{equation*}

It remains to control the third term.  Lemma~\ref{lem:graph}, applied uniformly
over $\eta\in\mathfrak E$, gives
\begin{align*}
 ((\mathrm{III})_t)_+
 &\le
 \sup_{\eta\in\mathfrak E}
 \left|
   g\!\left(
     \abf_t;
     \{f_{n,t}^{\jt,\eta}\}_{n=1}^{N}
   \right)
   -g(\abf_t;\Fcal)
 \right|\\
 &\le
 \Gamma_{\cal G}(T)
 \E_\omega\!\left[
   \sum_{n=1}^{N}
   e_{n,t}^{j_{n,t}}(\zbf_n^{\abf_t})
 \right].
\end{align*}
For every input $\zbf$,
\begin{align*}
 e_{n,t}^{j_{n,t}}(\zbf)
 &=
 b_t\sig_{n,t-1}^{j_{n,t}}(\zbf)+
 \left|
   \mu_{n,t-1}^{j_{n,t}}(\zbf)-f_n(\zbf)
 \right|.
\end{align*}
Both summands are nonnegative and, conditional on $\Theta_t$, are determined by
their input.  Define
\[
 M_{n,t}
 :=
 \left|
   \mu_{n,t-1}^{j_{n,t}}(\zbf_{n,t})
   -f_n(\zbf_{n,t})
 \right|.
\]
Lemma~\ref{lem:exchange} can therefore be applied to each term.  It follows
that
\begin{align*}
 \E[((\mathrm{III})_t)_+]
 &\le
 \Gamma_{\cal G}(T)b_t
 \sum_{n=1}^{N}
 \E[\sig_{n,t-1}^{j_{n,t}}(\zbf_{n,t})]\\
 &\quad+
 \Gamma_{\cal G}(T)
 \sum_{n=1}^{N}\E[M_{n,t}].
\end{align*}
Summing over $t$ and using $b_t\le b_T$ gives
\begin{align*}
\sum_{t=1}^{T}\E[((\mathrm{III})_t)_+] &\le
 \Gamma_{\cal G}(T)b_T
 \sum_{n=1}^{N}\sum_{t=1}^{T}
 \E[\sig_{n,t-1}^{j_{n,t}}(\zbf_{n,t})]\\
 &\qquad+
 \Gamma_{\cal G}(T)
 \sum_{n=1}^{N}\sum_{t=1}^{T}
 \E[M_{n,t}].
\end{align*}
Lemma~\ref{lem:mig}(b) controls the first double sum, and
Lemma~\ref{lem:latent} controls the second.  Hence
\begin{align*}
 &\sum_{t=1}^{T}\E[((\mathrm{III})_t)_+]\\
 &\quad\le
 \Gamma_{\cal G}(T)
 \sum_{n=1}^{N}
 \Bigg[
   b_T\sqrt{J_n}\,G_n(T)
   +\sqrt{\frac{2}{\pi}}\,G_n(T)\\[-1mm]
 &\hspace{34mm}
   +2\sqrt{2v_{n,T}J_nT\log J_n}
 \Bigg].
\end{align*}
Using $\sqrt{2/\pi}\le1$ and substituting this inequality and the optimism
bound into~\eqref{eq:two-regret-terms} yields
\begin{align*}
  &\BR(T)
\le \sqrt{2}\,N\Gamma_{\cal G}(T)(1+b_T) \nonumber\\
 & \!\!+ \!\Gamma_{\cal G}(T)
 \sum_{n=1}^{N}
 \!\!\Bigg[
   \big(b_T\sqrt{J_n}\!+\! 1\big)G_n(T)
  \! \!+\!\! 2\sqrt{2v_{n,T}J_nT\log J_n}
 \Bigg]
\end{align*}
which is exactly~\eqref{eq:main-bound}.
\end{proof}

\subsection{Proof of Corollary~\ref{cor:sublinear}}
\label{app:sublinear-proof}
\label{app:discharge}

\begin{proof}
The definition of $b_T$ in Theorem~\ref{thm:main} gives
$
  b_T
  =
  O\!\left(
    \sqrt{\log(N|\Acal|T)}
  \right).
$
Assumption~\ref{as:mig} gives
$
  G_n(T)
  =
  \widetilde O\!\left(
    T^{(1+c_n)/2}
  \right).
$
For a fixed DAG, polylogarithmic growth of $L_{\mu,T}$ and $L_{\sigma,T}$ makes
$\Gamma_{\cal G}(T)$ polylogarithmic in $T$.  Polylogarithmic growth of
$D_{n,T}$ also makes $\sqrt{v_{n,T}}$ polylogarithmic, so the cross-kernel term
is
$
  \widetilde O(\sqrt{J_nT}).
$
Since $c_n\ge0$ and $\sqrt{T}\le T^{(1+c_n)/2}$, applying these estimates to~\eqref{eq:main-bound} gives
\[
  \BR(T)
  =
  \widetilde O\!\left(
    \Delta_{\cal G}^{L_{\cal G}}
    \sum_{n=1}^{N}
    \sqrt{J_n}\,
    T^{(1+c_n)/2}
  \right).
\]
Finally, $c_n<1$ implies $(1+c_n)/2<1$ for every node.  The graph and the
number of nodes are fixed, while all remaining factors are polylogarithmic.
Therefore,
\[
  \frac{\BR(T)}{T}\longrightarrow0.
\]
\end{proof}

\subsection{Interpretation of the Assumptions}
\label{app:assumption-details}

Assumption~\ref{as:smoothness} is horizon-wise rather than global in time.  At
each fixed horizon, it supplies finite Lipschitz constants for the posterior
means and standard deviations.  These constants enter only through the graph
amplification factor $\Gamma_{\cal G}(T)$.  The corollary requires their growth
to be at most polylogarithmic so that graph propagation does not destroy
sublinearity.

Assumption~\ref{as:mig} is the standard GP complexity condition used to control
cumulative posterior variance.  The fixed-kernel part of
Lemma~\ref{lem:mig} applies directly to the latent true kernel.  The sampled
kernel sequence is handled by partitioning the rounds according to the sampled
index, which introduces the factor $\sqrt{J_n}$.

Assumption~\ref{as:spread} controls only the instantaneous separation of the
finite collection of posterior means.  It is not summed directly over time.
Instead, Lemma~\ref{lem:latent} converts this separation into predictive
information about $j_n^\star$.  The cumulative information is bounded by the
finite entropy budget
$H(j_n^\star)\le\log J_n$.

\subsection{Scope of the guarantee}
The argument covers the idealized exact-posterior version of MAKE on a known
fixed DAG under soft interventions and full-network feedback.  It assumes a
finite action set, one objective, Gaussian exogenous noise with known variance,
a finite dictionary of fully specified kernels containing the data-generating
kernel at every node, exact posterior kernel weights, exact posterior sampling,
and exact maximization of the sampled expected reward.

\section{Supporting lemmas}
\label{app:supporting-lemmas}

This section collects  all supporting
results used in the proof of Theorem~1. 

\begin{lemma}[Posterior factorization and matching]
\label{lem:posterior-matching}
Under full-network feedback,
\begin{equation*}
\begin{aligned}
 p(\jstar=\jj,\Fcal\mid\Hcal_{t-1})
=
\prod_{n=1}^{N}
\left[
  w_{n,t-1}^{j_n}
  p\!\left(
    f_n
    \mid
    j_n^\star=j_n,\Dcal_{n,t-1}
  \right)
\right].
\end{aligned}
\end{equation*}
Consequently,
\begin{equation*}
\begin{aligned}
 (\jt,\tilde{\Fcal}_t)
 &\stackrel{d}{=}
 (\jstar,\Fcal)\mid\Hcal_{t-1},\ \ \ 
 (\jt,\abf_t)
 \stackrel{d}{=}
 (\jstar,\abf^\star)\mid\Hcal_{t-1}.
\end{aligned}
\end{equation*}
For every integrable measurable transformation
$\Phi_t^{\jj}(\abf)$ determined by
$(\Hcal_{t-1},\jj,\abf)$,
\begin{equation*}
 \E\!\left[
   \Phi_t^{\jstar}(\abf^\star)
   -\Phi_t^{\jt}(\abf_t)
 \right]
 =0.
\end{equation*}
In particular,
\[
  \E\!\left[
    U_t^{\jstar}(\abf^\star)
    -U_t^{\jt}(\abf_t)
  \right]
  =0.
\]
\end{lemma}

\begin{proof}
The node-wise priors are independent.  Under full-network feedback, every node
provides one observation per round, and the likelihood therefore factorizes
across nodes.  Bayes' rule gives the stated posterior factorization.  MAKE
draws $(\jt,\tilde{\Fcal}_t)$ from this exact posterior.  The posterior-sampling
identity~\citep{russo2014} gives
\[
  (\jt,\tilde{\Fcal}_t)
  \stackrel{d}{=}
  (\jstar,\Fcal)\mid\Hcal_{t-1}.
\]
Applying the optimizer map $\alpha$ gives the corresponding identity for the
kernel-action pairs.  The transformation identity follows from conditional
expectation and the tower property.
\end{proof}

\begin{lemma}[Node-wise non-anticipativity]
\label{lem:nonanticipativity}
Let $\mathcal Z_{n,t}
  :=
  \sigma(\Hcal_{t-1},\zbf_{n,t}).
$
Then $
  (j_n^\star,f_n)
  \perp\!\!\!\perp
  \zbf_{n,t}
  \mid\Hcal_{t-1}.$
Consequently,
\[
  \Prob(j_n^\star=j\mid\mathcal Z_{n,t})
  =w_{n,t-1}^j,
\]
and
\begin{equation*}
\begin{aligned}
 f_n(\zbf_{n,t})
 |\{j_n^\star\!=\! j,\mathcal Z_{n,t}\}
 \!\sim\!
 \Ncal\!\left(\!
   \mu_{n,t-1}^j(\zbf_{n,t}),
   \big(\sig_{n,t-1}^j(\zbf_{n,t})\big)^2
\!\right),
\end{aligned}
\end{equation*}
while
\begin{equation*}
\begin{aligned}
 &x_{n,t}
 |\{j_n^\star\!=\! j,\mathcal Z_{n,t}\}\!\sim\!
 \Ncal\Big(
   \!\mu_{n,t-1}^j(\zbf_{n,t}),
   \big(\!\sig_{n,t-1}^j(\zbf_{n,t})\big)^2
  \!\! +\!\sigma_{\boldsymbol\epsilon}^2
 \Big).
\end{aligned}
\end{equation*}
The same posterior-residual statement holds at a fresh-rollout input
$\zbf_n^{\abf}$ when $\abf$ is fixed or is measurable with respect to a fresh
posterior draw independent of $(\jstar,\Fcal)$ conditional on the history.
\end{lemma}

\begin{proof}
Conditional on $\Hcal_{t-1}$, the current Thompson draw is independent of the
latent true model, and $\abf_t$ is measurable with respect to that draw.  In a
topological rollout, $\zbf_{n,t}$ depends only on $\abf_t$, the current
exogenous noises, and the true mechanisms at strict ancestors of node $n$.
The posterior factorization in Lemma~\ref{lem:posterior-matching} makes these
ancestor mechanisms conditionally independent of $(j_n^\star,f_n)$.  The
current noises are also independent of all mechanisms.  This proves the stated
conditional independence.  Evaluating the exact node-$n$ GP posterior and its
noisy predictive distribution at the non-anticipating input gives the remaining
claims.  A fresh rollout has the same ancestor-only dependence, so the same
argument applies.
\end{proof}

\begin{lemma}[Graph propagation]
\label{lem:graph}
Fix $t$, an action $\abf$, a kernel assignment $\jj$, and
$\eta\in\mathfrak E$.  Let
$\widehat \Fcal=\{f_{n,t}^{\jj,\eta}\}_{n=1}^{N}$ and define
\begin{equation*}
\begin{aligned}
 e_{n,t}^{j_n}(\zbf)
 &:={}
 b_t\sig_{n,t-1}^{j_n}(\zbf)
 +\left|
   \mu_{n,t-1}^{j_n}(\zbf)-f_n(\zbf)
 \right|.
\end{aligned}
\end{equation*}
Then
\begin{equation*}
\begin{aligned}
 &|g(\abf;\widehat{\Fcal} )-g(\abf;\Fcal)|\le
 \Gamma_{\cal G}(T)
 \E_\omega\!\left[
   \sum_{n=1}^{N}
   e_{n,t}^{j_n}(\zbf_n^{\abf})
 \right].
\end{aligned}
\end{equation*}
The corresponding inequality holds pathwise before the fresh-noise expectation
is taken.
\end{lemma}

\begin{proof}
Index the nodes in topological order and couple the true and bridge rollouts
using the same exogenous-noise vector.  Let $x_n$ and $\widehat x_n$ be the
resulting node values and write $ \Delta_n:=|x_n-\widehat x_n|$. For brevity, write
$\zbf_n:=\zbf_n^{\abf}$
and let $\widehat\zbf_n$ denote the corresponding bridge-rollout input.
The shared noise cancels from every node-wise difference.

For a root node, the true and bridge inputs coincide.  Since
$|\eta_n(\zbf)|\le1$
for every $\zbf$,
\begin{equation*}
\begin{aligned}
 \Delta_n
 &\le
 \left|
   f_n(\zbf_n)-\mu_{n,t-1}^{j_n}(\zbf_n)
 \right|+
 b_t\sig_{n,t-1}^{j_n}(\zbf_n)=e_{n,t}^{j_n}(\zbf_n).
\end{aligned}
\end{equation*}
For a non-root node, adding and subtracting
$\mu_{n,t-1}^{j_n}(\zbf_n)$ gives
\begin{align*}
 \Delta_n
 &\le
 \left|
   f_n(\zbf_n)-\mu_{n,t-1}^{j_n}(\zbf_n)
 \right|\\
 &\quad+
 \left|
   \mu_{n,t-1}^{j_n}(\zbf_n)
   -\mu_{n,t-1}^{j_n}(\widehat\zbf_n)
 \right|+
 b_t\sig_{n,t-1}^{j_n}(\widehat\zbf_n).
\end{align*}
Assumption~\ref{as:smoothness} implies
\begin{align*}
 \Delta_n
 &\le
 e_{n,t}^{j_n}(\zbf_n)
 +c_t\|\zbf_n-\widehat\zbf_n\|,
\end{align*}
where
$
c_t
:=
L_{\mu,T}+b_tL_{\sigma,T}.
$
The action component is the same in both rollouts, so the input difference is
caused only by the parent values.  Hence
\[
  \|\zbf_n-\widehat\zbf_n\|
  \le
  \sum_{\ell\in\pa(n)}\Delta_\ell.
\]
We obtain the recursion
\begin{equation}
 \Delta_n
 \le
 e_{n,t}^{j_n}(\zbf_n)
 +c_t\sum_{\ell\in\pa(n)}\Delta_\ell.
 \label{eq:node-recursion}
\end{equation}
The same formula holds at a root with an empty parent sum.

Let $L_n$ be the length of the longest directed path ending at node $n$, with
$L_n=0$ at a root, and set $\bar L_t:=1+c_t$.  We prove by induction that
\begin{equation}
 \Delta_n
 \le
 \Delta_{\cal G}^{L_n}\bar L_t^{L_n}
 \sum_{r=1}^{n}e_{r,t}^{j_r}(\zbf_r).
 \label{eq:node-induction-claim}
\end{equation}
At a root, this follows directly from~\eqref{eq:node-recursion}.  Suppose it
holds for every node preceding a non-root node $n$.  For every
$\ell\in\pa(n)$, topological ordering gives $\ell<n$ and
$L_\ell\le L_n-1$.  Since $\Delta_{\cal G},\bar L_t\ge1$,
\begin{equation*}
\begin{aligned}
 \Delta_\ell
 &\le
 \Delta_{\cal G}^{L_n-1}
 \bar L_t^{L_n-1}
 \sum_{r=1}^{n-1}e_{r,t}^{j_r}(\zbf_r).
\end{aligned}
\end{equation*}
There are at most $\Delta_{\cal G}$ parents, and therefore
\begin{equation*}
\begin{aligned}
 \sum_{\ell\in\pa(n)}\Delta_\ell
 &\le
 \Delta_{\cal G}^{L_n}
 \bar L_t^{L_n-1}
 \sum_{r=1}^{n-1}e_{r,t}^{j_r}(\zbf_r).
\end{aligned}
\end{equation*}
Substituting this inequality into~\eqref{eq:node-recursion}, using
$c_t\le\bar L_t$, and then using
$\Delta_{\cal G}^{L_n}\bar L_t^{L_n}\ge1$ proves
\eqref{eq:node-induction-claim}.

At the reward node, $L_N=L_{\cal G}$. Since
$b_t\le b_T$, we have
\[
\Delta_{\cal G}^{L_{\cal G}}
\bar L_{t}^{L_{\cal G}}
\le
\Gamma_{\cal G}(T).
\]
Therefore, pathwise,
\[
 |Y^{\abf}-\widehat Y^{\abf}|
 \le
 \Gamma_{\cal G}(T)
 \sum_{n=1}^{N}
 e_{n,t}^{j_n}(\zbf_n^{\abf}).
\]
Taking the fresh-noise expectation and applying
$|\E X|\le\E|X|$ completes the proof.
\end{proof}

\begin{lemma}[Cumulative posterior standard deviation]
\label{lem:mig}
For every node $n$, the following bounds hold:
\begin{enumerate}
 \item[(a)] For every fixed kernel $j$,
 \[
   \sum_{t=1}^{T}
   \E[\sig_{n,t-1}^{j}(\zbf_{n,t})]
   \le G_n(T).
 \]
 The same inequality holds for the random but time-invariant index
 $j=j_n^\star$ after averaging over $j_n^\star$.
 \item[(b)] For the sampled indices,
 \[
   \sum_{t=1}^{T}
   \E[\sig_{n,t-1}^{j_{n,t}}(\zbf_{n,t})]
   \le\sqrt{J_n}\,G_n(T).
 \]
\end{enumerate}
\end{lemma}

\begin{proof}
Fix a node $n$.  For a fixed kernel $j$ and any realized adaptive input
sequence, the standard GP information-gain inequality gives
\begin{equation*}
\begin{aligned}
 &\sum_{t=1}^{T}
 \big(\sig_{n,t-1}^{j}(\zbf_{n,t})\big)^2\le
 \frac{2\gamma_{n,T}^{j}}
      {\log(1+\sigma_{\boldsymbol\epsilon}^{-2})}.
\end{aligned}
\end{equation*}
This pathwise bound remains valid for adaptive inputs because maximum
information gain upper-bounds the information of every realized design.
Cauchy-Schwarz over time and Assumption~\ref{as:mig} give
\begin{align*}
 \sum_{t=1}^{T}
 \sig_{n,t-1}^{j}(\zbf_{n,t})
 &\le
 \left[
   \frac{2T\gamma_{n,T}^{j}}
        {\log(1+\sigma_{\boldsymbol\epsilon}^{-2})}
 \right]^{1/2}\le G_n(T).
\end{align*}
Taking expectation proves the fixed-$j$ claim.  On every branch
$j_n^\star=j$, the same pathwise inequality holds.  Averaging over the mutually
exclusive branches gives
\[
  \sum_{t=1}^{T}
  \E[\sig_{n,t-1}^{j_n^\star}(\zbf_{n,t})]
  \le G_n(T).
\]

For the sampled indices, partition the rounds according to the sampled kernel:
\[
  \Tcal_{n,j}:=\{t\le T:j_{n,t}=j\},
  \qquad
  T_{n,j}:=|\Tcal_{n,j}|.
\]
Then $\sum_jT_{n,j}=T$.  Enumerate the rounds in $\Tcal_{n,j}$ as
$t_{j,1}<\cdots<t_{j,T_{n,j}}$.  Let
$\bar\sig_{n,k-1}^{j}$ be the posterior standard deviation obtained by
conditioning kernel $j$ only on the observations from the preceding selected
rounds.  The actual posterior conditions on a superset of these observations.
Thus,
\[
  \sig_{n,t_{j,k}-1}^{j}(\zbf_{n,t_{j,k}})
  \le
  \bar\sig_{n,k-1}^{j}(\zbf_{n,t_{j,k}}).
\]
Applying Cauchy--Schwarz and the information-gain bound to this subsequence
gives
\begin{align*}
 \sum_{t\in\Tcal_{n,j}}
 \sig_{n,t-1}^{j}(\zbf_{n,t})&\le
 \left[
   \frac{2T_{n,j}\gamma_{n,T_{n,j}}^{j}}
        {\log(1+\sigma_{\boldsymbol\epsilon}^{-2})}
 \right]^{1/2}\\
 &\quad\le
 C_nT_{n,j}^{(1+c_n)/2}
 \log^{q_n/2}(T+1),
\end{align*}
where
\[
  C_n
  :=
  \left[
    \frac{2C_{\gamma,n}}
         {\log(1+\sigma_{\boldsymbol\epsilon}^{-2})}
  \right]^{1/2}.
\]
Summing over kernels and applying Cauchy--Schwarz across the $J_n$ kernel
subsequences yields
\begin{align*}
 &\sum_{t=1}^{T}
 \sig_{n,t-1}^{j_{n,t}}(\zbf_{n,t})\le
 C_n\sqrt{J_n}\log^{q_n/2}(T+1)
 \!\!\left(
   \sum_{j=1}^{J_n}T_{n,j}^{1+c_n}
\!\!\! \right)^{1/2}\!\!\!\!\!\! .
\end{align*}
Since $1+c_n\ge1$,
\[
  \sum_{j=1}^{J_n}T_{n,j}^{1+c_n}
  \le
  \left(\sum_{j=1}^{J_n}T_{n,j}\right)^{1+c_n}
  =T^{1+c_n}.
\]
The sampled-width sum is therefore at most
$\sqrt{J_n}G_n(T)$ on every realization.  Taking expectation proves part (b).
\end{proof}

\begin{lemma}[Exact control of the optimism deficit]
\label{lem:optimism}
Under Assumption~\ref{as:smoothness},
\begin{equation*}
\begin{aligned}
 &\sum_{t=1}^{T}
 \E\!\left[
   \big(
     g(\abf^\star;\Fcal)
     -U_t^{\jstar}(\abf^\star)
   \big)_+
 \right]\le
 \sqrt{2}\,N\Gamma_{\cal G}(T)(1+b_T).
\end{aligned}
\end{equation*}
\end{lemma}

\begin{proof}
Fix a round $t$ and a deterministic action $\abf\in\Acal$.  When
$\sig_{n,t-1}^{j_n^\star}(\zbf)>0$, define
\begin{equation*}
\begin{aligned}
 q_{n,t}^\star(\zbf)
 &:={}
 \frac{
   f_n(\zbf)-\mu_{n,t-1}^{j_n^\star}(\zbf)
 }{
   b_t\sig_{n,t-1}^{j_n^\star}(\zbf)
 },
\end{aligned}
\end{equation*}
and set $q_{n,t}^\star(\zbf)=0$ when the posterior variance is zero.  Let
\[
  \eta_n^\star(\zbf)
  :=
  \max\{-1,\min\{1,q_{n,t}^\star(\zbf)\}\}.
\]
This is a measurable selector in $\mathfrak E$.  Let $\widehat {\Fcal}^\star$ be the
corresponding bridge model and couple it with the true rollout using the same
fresh noise.  The bridge-envelope property gives
\[
  U_t^{\jstar}(\abf)
  \ge
  g(\abf;\widehat {\Fcal}^\star).
\]

Define the event
\begin{equation*}
\begin{aligned}
 \Ecal_{t,\abf}
 :=
 \bigcap_{n=1}^{N}
 \Big\{
 &|f_n(\zbf_n^{\abf})
   -\mu_{n,t-1}^{j_n^\star}(\zbf_n^{\abf})|\le
 b_t\sig_{n,t-1}^{j_n^\star}(\zbf_n^{\abf})
 \Big\}.
\end{aligned}
\end{equation*}
On $\Ecal_{t,\abf}$, the clipping is inactive at every true-rollout input.  At
a root, the two rollouts have the same action input and noise, and the projected
bridge equals the true mechanism at that input.  If all parents of node $n$
coincide, the two rollouts reach the same input, and the same argument gives the
same value at node $n$.  Induction over the topological order therefore yields
\[
  Y^{\abf}=\widehat Y^{\star,\abf}
  \quad\text{on }\Ecal_{t,\abf}.
\]

For each node, define the band-violation event
\begin{equation*}
\begin{aligned}
 B_{n,t,\abf}
 :=
 \Big\{
 &|f_n(\zbf_n^{\abf})
   -\mu_{n,t-1}^{j_n^\star}(\zbf_n^{\abf})|>
 b_t\sig_{n,t-1}^{j_n^\star}(\zbf_n^{\abf})
 \Big\}.
\end{aligned}
\end{equation*}
Lemma~\ref{lem:nonanticipativity} implies that, conditional on the history,
the latent index, and the non-anticipating rollout input, the standardized
posterior residual is standard normal whenever the posterior variance is
positive.  It is zero almost surely when that variance is zero.  Thus,
\[
  \Prob(B_{n,t,\abf})
  \le
  2\exp\!\left(-\frac{b_t^2}{2}\right).
\]
A union bound gives
\begin{equation*}
\begin{aligned}
 \Prob(\Ecal_{t,\abf}^{c})
 &\le
 2N\exp\!\left(-\frac{b_t^2}{2}\right).
\end{aligned}
\end{equation*}

The pathwise graph-propagation bound applied to $\widehat {\Fcal}^\star$ gives
\begin{align*}
 |Y^{\abf}-\widehat Y^{\star,\abf}|
 &\le
 \Gamma_{\cal G}(T)
 \sum_{n=1}^{N}
 \Big[
   b_t\sig_{n,t-1}^{j_n^\star}(\zbf_n^{\abf})+|R_{n,t}^{\abf}|
 \Big],
\end{align*}
where
\[
  R_{n,t}^{\abf}
  :=
  \mu_{n,t-1}^{j_n^\star}(\zbf_n^{\abf})
  -f_n(\zbf_n^{\abf}).
\]
Using
$(\sum_nu_n)^2\le N\sum_nu_n^2$ and
$(x+y)^2\le2x^2+2y^2$, followed by kernel normalization and the conditional GP
posterior variance, gives
\begin{equation*}
\begin{aligned}
 &\E\!\left[
   (Y^{\abf}-\widehat Y^{\star,\abf})^2
 \right]\le
 2\Gamma_{\cal G}(T)^2N^2(1+b_t^2).
\end{aligned}
\end{equation*}

Since the coupled difference is zero on $\Ecal_{t,\abf}$,
\begin{align*}
 &\big(
   g(\abf;\Fcal)-U_t^{\jstar}(\abf)
 \big)_+\le
 \E_\omega\!\left[
   |Y^{\abf}-\widehat Y^{\star,\abf}|
   \ind\{\Ecal_{t,\abf}^{c}\}
 \right].
\end{align*}
Taking expectation and applying Cauchy--Schwarz yields
\begin{align*}
 &\E\!\left[
   \big(
     g(\abf;\Fcal)-U_t^{\jstar}(\abf)
   \big)_+
 \right]\le
 2\Gamma_{\cal G}(T)N^{3/2}
 \sqrt{1+b_t^2}\,
 e^{-b_t^2/4}.
\end{align*}
The definition of $b_t$ gives
\[
  e^{-b_t^2/4}
  =
  \frac{1}
  {|\Acal|\sqrt{2N}(1+t)^2}.
\]
Since $\sqrt{1+b_t^2}\le1+b_t$,
\begin{equation*}
\begin{aligned}
 &\E\!\left[
   \big(
     g(\abf;\Fcal)-U_t^{\jstar}(\abf)
   \big)_+
 \right]\le
 \frac{
   \sqrt{2}\,N\Gamma_{\cal G}(T)(1+b_t)
 }{
   |\Acal|(1+t)^2
 }.
\end{aligned}
\end{equation*}
The optimizer $\abf^\star$ takes values in the finite set $\Acal$.  Summing the
preceding nonnegative bound over all actions gives
\begin{equation*}
\begin{aligned}
 &\E\!\left[
   \big(
     g(\abf^\star;\Fcal)
     -U_t^{\jstar}(\abf^\star)
   \big)_+
 \right]\le
 \frac{
   \sqrt{2}\,N\Gamma_{\cal G}(T)(1+b_t)
 }{(1+t)^2}.
\end{aligned}
\end{equation*}
Finally, sum over $t$ and use
$b_t\le b_T$ and
$\sum_{t\ge1}(1+t)^{-2}\le1$.
\end{proof}

\begin{lemma}[Rollout--feedback exchange]
\label{lem:exchange}
Fix $t,n$ and recall the sigma-field $\Theta_t$ defined above.
For every nonnegative measurable function $h_t$ determined by
$\Theta_t$,
\[
  \E[h_t(\zbf_n^{\abf_t})]
  =
  \E[h_t(\zbf_{n,t})].
\]
The identity also holds for integrable signed functions.
\end{lemma}

\begin{proof}
Conditional on $\Theta_t$, the selected action and all true mechanisms are
fixed.  Let $\boldsymbol\epsilon_t$ be the noise vector used in the realized
round and let $\boldsymbol\epsilon_t'$ be an independent copy used for the
fresh rollout.  Both are independent of $\Theta_t$ and have the same
conditional law.  For fixed action and mechanisms, the topological SCM
recursion defines a measurable map $\Psi_{n,t}$ from the noise vector to the
input of node $n$.  Hence
\[
  \zbf_{n,t}=\Psi_{n,t}(\boldsymbol\epsilon_t),
  \qquad
  \zbf_n^{\abf_t}=\Psi_{n,t}(\boldsymbol\epsilon_t').
\]
The two inputs have the same conditional distribution given $\Theta_t$.
Conditional expectation followed by the tower property proves the result.  For
a signed function, apply the same argument to its positive and negative parts.
\end{proof}

\begin{lemma}[Latent-kernel posterior-mean error]
\label{lem:latent}
For every node $n$,
\begin{align*}
 &\sum_{t=1}^{T}
 \E\!\left[
   \left|
     \mu_{n,t-1}^{j_{n,t}}(\zbf_{n,t})
     -f_n(\zbf_{n,t})
   \right|
 \right]\\
 &\quad\le
 \sqrt{\frac{2}{\pi}}\,G_n(T)
 +2\sqrt{
   2v_{n,T}J_nT\log J_n
 }.
\end{align*}
For $J_n=1$, the second term is zero.
\end{lemma}

\begin{proof}At round $t$, condition on $\mathcal Z_{n,t}$.  Under kernel $j$, define the
noisy posterior predictive law
\[
  p_{n,t}^j
  :=
  \Ncal\!\left(
    \mu_{n,t-1}^j(\zbf_{n,t}),
    v_{n,t}^j
  \right),
\]
where
\[
  v_{n,t}^j
  :=
  \big(\sig_{n,t-1}^j(\zbf_{n,t})\big)^2
  +\sigma_{\boldsymbol\epsilon}^2.
\]
Let
\[
  \bar p_{n,t}
  :=
  \sum_{j=1}^{J_n}w_{n,t-1}^jp_{n,t}^j
\]
and define the one-step predictive information
\begin{equation*}
\begin{aligned}
 \iota_{n,t}
 &:={}
 \sum_{j=1}^{J_n}w_{n,t-1}^j
 \mathrm{KL}(p_{n,t}^j\|\bar p_{n,t}).
\end{aligned}
\end{equation*}
By Lemma~\ref{lem:nonanticipativity}, the posterior probability of
$j_n^\star=j$ conditional on $\mathcal Z_{n,t}$ is $w_{n,t-1}^j$, and the
conditional law of $x_{n,t}$ on this branch is $p_{n,t}^j$.  Therefore,
\[
  \E[\iota_{n,t}]
  =
  I(j_n^\star;x_{n,t}\mid\mathcal Z_{n,t}).
\]
The current input does not reveal the node-$n$ latent index beyond the history,
so
\[
  H(j_n^\star\mid\mathcal Z_{n,t})
  =
  H(j_n^\star\mid\Hcal_{t-1}).
\]
Full-network feedback places $(\zbf_{n,t},x_{n,t})$ in the next history.  Hence
\[
  \sigma(\mathcal Z_{n,t},x_{n,t})
  \subseteq
  \Hcal_t
  \subseteq
  \mathcal Z_{n,t+1}.
\]
The conditional mutual-information identity and monotonicity of conditional
entropy give
\begin{align*}
 \E[\iota_{n,t}]
 &\le
 H(j_n^\star\mid\mathcal Z_{n,t})
 -H(j_n^\star\mid\mathcal Z_{n,t+1}).
\end{align*}
Summing over time telescopes, and therefore
\begin{align}
 \sum_{t=1}^{T}\E[\iota_{n,t}]
 &\le
 H(j_n^\star\mid\mathcal Z_{n,1})
 -H(j_n^\star\mid\mathcal Z_{n,T+1})
 \nonumber\\
 &\le
 H(j_n^\star)
 \le\log J_n.
 \label{eq:information-budget}
\end{align}

Insert the posterior mean associated with the latent true kernel:
\begin{align*}
 &\left|
   \mu_{n,t-1}^{j_{n,t}}(\zbf_{n,t})
   -f_n(\zbf_{n,t})
 \right|\le
 D_{n,t}^{\rm cross}
 +D_{n,t}^{\rm true},
\end{align*}
where
\begin{align*}
 D_{n,t}^{\rm cross}
 &:={}
 \left|
   \mu_{n,t-1}^{j_{n,t}}(\zbf_{n,t})
   -\mu_{n,t-1}^{j_n^\star}(\zbf_{n,t})
 \right|,\\
 D_{n,t}^{\rm true}
 &:={}
 \left|
   \mu_{n,t-1}^{j_n^\star}(\zbf_{n,t})
   -f_n(\zbf_{n,t})
 \right|.
\end{align*}
Conditional on $(j_n^\star,\mathcal Z_{n,t})$, the residual in
$D_{n,t}^{\rm true}$ is centered Gaussian with standard deviation
$\sig_{n,t-1}^{j_n^\star}(\zbf_{n,t})$.  Since
$\E|Z|=s\sqrt{2/\pi}$ for $Z\sim\Ncal(0,s^2)$,
Lemma~\ref{lem:mig}(a) gives
\begin{equation}
 \sum_{t=1}^{T}\E[D_{n,t}^{\rm true}]
 \le
 \sqrt{\frac{2}{\pi}}\,G_n(T).
 \label{eq:true-kernel-error}
\end{equation}

At the realized input, abbreviate
\[
  d_{n,t}^j
  :=
  \mu_{n,t-1}^j(\zbf_{n,t})
  -\bar\mu_{n,t-1}(\zbf_{n,t})
\]
and define
\[
  V_{n,t}
  :=
  \sum_{j=1}^{J_n}
  w_{n,t-1}^j(d_{n,t}^j)^2.
\]
The triangle inequality gives
\[
  D_{n,t}^{\rm cross}
  \le
  |d_{n,t}^{j_{n,t}}|
  +|d_{n,t}^{j_n^\star}|.
\]
Conditioning on $\mathcal Z_{n,t}$ and applying Cauchy--Schwarz to the posterior
weights gives
\begin{equation}
 \E[|d_{n,t}^{j_n^\star}|]
 \le
 \sqrt{\E[V_{n,t}]}.
 \label{eq:true-index-spread}
\end{equation}

The current input may depend on the Thompson draw.  Condition first on
$\Hcal_{t-1}$ and partition over the branches $j_{n,t}=j$.  Positive initial
weights and positive Gaussian marginal likelihoods imply
$w_{n,t-1}^j>0$.  Let $V_{n,t}^{(j)}$ be the value of $V_{n,t}$ on the branch
$j_{n,t}=j$.  Since
\[
  w_{n,t-1}^j(d_{n,t}^j)^2
  \le
  V_{n,t}^{(j)},
\]
we have
\[
  |d_{n,t}^j|
  \le
  \sqrt{V_{n,t}^{(j)}/w_{n,t-1}^j}.
\]
Using the categorical sampling probabilities, Jensen's inequality, and then
Cauchy--Schwarz over the kernel branches gives
\begin{align*}
 &\E[|d_{n,t}^{j_{n,t}}|\mid\Hcal_{t-1}]\le
 \left[
   J_n\E[V_{n,t}\mid\Hcal_{t-1}]
 \right]^{1/2}.
\end{align*}
Taking expectation and applying Jensen once more yields
\begin{equation}
 \E[|d_{n,t}^{j_{n,t}}|]
 \le
 \sqrt{J_n\E[V_{n,t}]}.
 \label{eq:sampled-index-spread}
\end{equation}
Combining~\eqref{eq:true-index-spread} and
\eqref{eq:sampled-index-spread},
\begin{equation}
 \E[D_{n,t}^{\rm cross}]
 \le
 (\sqrt{J_n}+1)\sqrt{\E[V_{n,t}]}.
 \label{eq:cross-spread}
\end{equation}

It remains to control $V_{n,t}$.  Conditional on $\mathcal Z_{n,t}$, the mixture
$\bar p_{n,t}$ has mean
$\bar\mu_{n,t-1}(\zbf_{n,t})$.  For every $\lambda\in\Real$,
\begin{align*}
 &\E_{X\sim\bar p_{n,t}}
 \exp\!\left(
   \lambda[
     X-\bar\mu_{n,t-1}(\zbf_{n,t})
   ]
 \right)\\
 &\quad=
 \sum_{j=1}^{J_n}w_{n,t-1}^j
 \exp\!\left(
   \lambda d_{n,t}^j
   +\frac{\lambda^2v_{n,t}^j}{2}
 \right).
\end{align*}
Kernel normalization gives
$v_{n,t}^j\le1+\sigma_{\boldsymbol\epsilon}^2$.  Assumption~\ref{as:spread}
gives $|d_{n,t}^j|\le D_{n,T}$, and the weighted mean of the $d_{n,t}^j$ is
zero.  Hoeffding's lemma therefore implies
\begin{equation}
 \E_{X\sim\bar p_{n,t}}
 e^{\lambda[X-\E_{\bar p_{n,t}}X]}
 \le
 e^{\lambda^2v_{n,T}/2}.
 \label{eq:mixture-subgaussian}
\end{equation}
Thus the predictive mixture is $v_{n,T}$-sub-Gaussian around its mean.

For probability laws $P\ll Q$, the variational change-of-measure inequality
gives
\begin{equation*}
\begin{aligned}
 \lambda(\E_PX-\E_QX)
 &\le
 \mathrm{KL}(P\|Q)+
 \log\E_Qe^{\lambda(X-\E_QX)}.
\end{aligned}
\end{equation*}
Apply this inequality with $P=p_{n,t}^j$ and $Q=\bar p_{n,t}$.  Using
\eqref{eq:mixture-subgaussian}, choosing the sign of $\lambda$ to match
$d_{n,t}^j$, and optimizing over $|\lambda|$ gives
\[
  (d_{n,t}^j)^2
  \le
  2v_{n,T}\mathrm{KL}(p_{n,t}^j\|\bar p_{n,t}).
\]
Multiplying by $w_{n,t-1}^j$, summing over $j$, and using
\eqref{eq:information-budget} yields
\[
  \sum_{t=1}^{T}\E[V_{n,t}]
  \le
  2v_{n,T}\log J_n.
\]
Finally, summing~\eqref{eq:cross-spread} over time and applying
Cauchy--Schwarz gives
\begin{align*}
 \sum_{t=1}^{T}\E[D_{n,t}^{\rm cross}]
 &\le
 (\sqrt{J_n}+1)
 \sqrt{
   T\sum_{t=1}^{T}\E[V_{n,t}]
 }\\
 &\le
 (\sqrt{J_n}+1)
 \sqrt{2v_{n,T}T\log J_n}\\
 &\le
 2\sqrt{2v_{n,T}J_nT\log J_n}.
\end{align*}
The final inequality uses
$\sqrt{J_n}+1\le2\sqrt{J_n}$ for $J_n\ge2$.  When $J_n=1$, the sampled and
latent indices coincide, so the cross-kernel term is zero.  Adding
\eqref{eq:true-kernel-error} completes the proof.
\end{proof}

\section{Implementation Details}
\label{app:impl}

\noindent{\bf Software and hardware.}
All methods are implemented in PyTorch on top of BoTorch and GPyTorch,
and every computation is carried out in double precision on CPUs. The
single-objective experiments were run on a workstation with an AMD
Ryzen Threadripper PRO 7985WX (64 cores); the multi-objective
experiments were run on a Slurm cluster, one job per run, each granted
16 cores and 32\,GB of memory.

\smallskip
\noindent{\bf Surrogate model.}
The kernel dictionary is ${\cal K}=\{$RBF, Mat\'ern-3/2,
Mat\'ern-5/2$\}$, each with automatic relevance determination and a
learned output scale. We keep the standard BoTorch priors, a
$\mathrm{Gamma}(3.0,6.0)$ prior on the lengthscales and a
$\mathrm{Gamma}(2.0,0.15)$ prior on the output scale. Every node-kernel
pair is a fixed-noise GP with standardized outputs whose
hyperparameters are set by exact marginal likelihood with L-BFGS, refit
at each BO iteration. The ensemble weights of a node are the softmax of
its three log marginal likelihoods at temperature $1$.

\smallskip
\noindent{\bf Acquisition.}
A posterior sample is drawn pathwise, using 1024 spectral samples in RF vector per node. In the multi-objective setting the HVI is averaged over 20 such samples, whereas the
fixed-kernel baselines evaluate the same acquisition with $128$ Sobol
quasi-Monte-Carlo samples of their single posterior. The acquisition is
maximized by multi-start L-BFGS-B with $10d$ restarts and $100d$ raw
samples, where $d$ is the dimension of the intervention vector, and one
intervention is selected per iteration.

\smallskip
\noindent{\bf Baselines.}
The baselines use the hyperparameters of \citet{sussex2023mcbo},
including its exploration coefficients: $\beta=0.5$ for MCBO on the
function networks and on \textsc{ToyGraph}, $\beta=5.0$ for MCBO on
\textsc{PSAGraph}, and $\beta=2.0$ for GP-UCB. Each baseline is
restricted to the single kernel of its own original paper, RBF for
EICBO and Mat\'ern-5/2 for EIFN, GP-UCB, MCBO, MO-MCBO, MOCBO, TSEMO,
and ParEGO. MAKE has no exploration coefficient to set.

\begin{figure*}[t]
  \centering
  \includegraphics[width=0.81\textwidth]{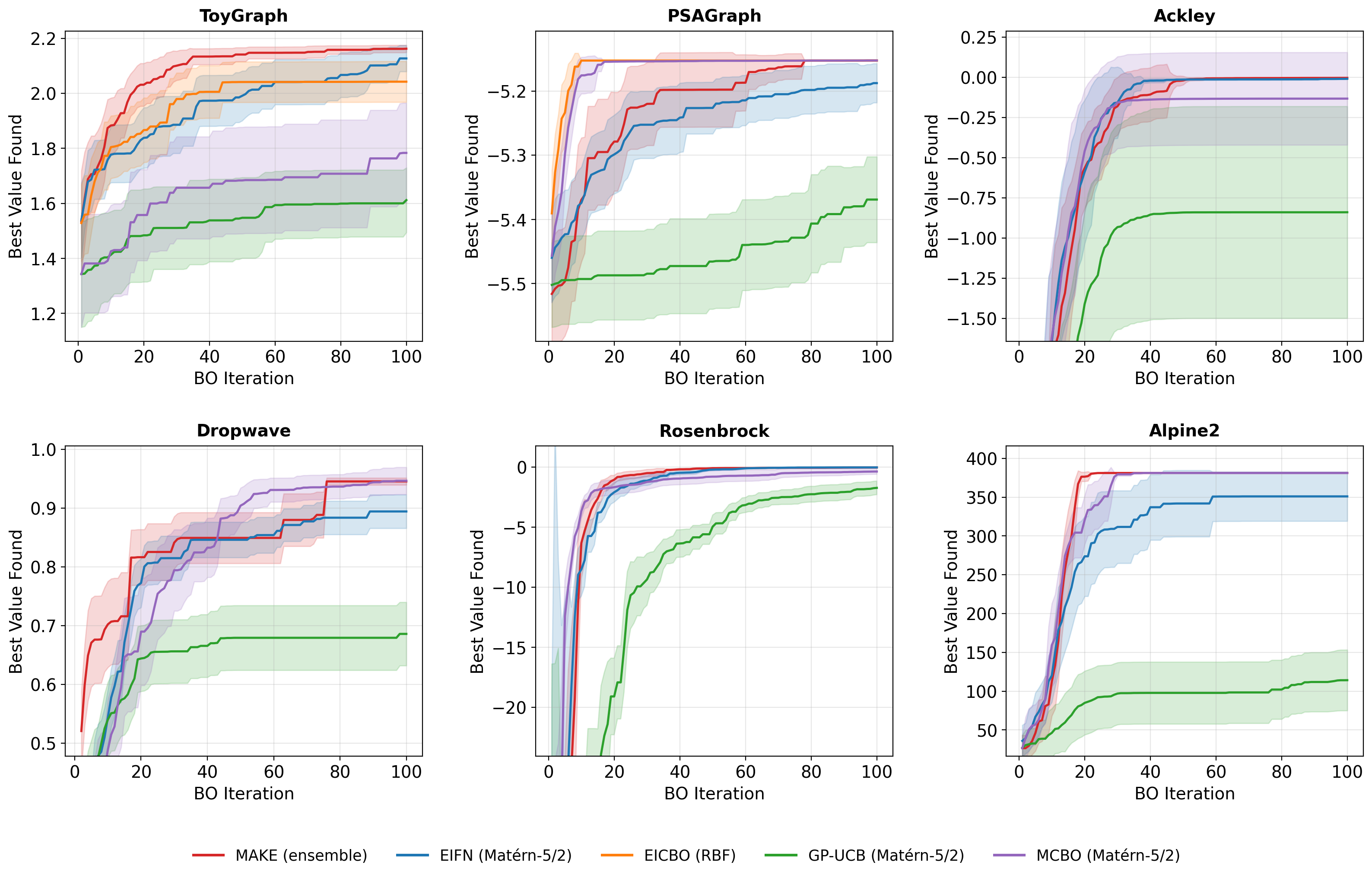}
  \caption{Best expected reward against the number of BO iterations on
  the six single-objective benchmarks.}
  \label{fig:best-reward-6panel}
\end{figure*}

\section{Average Expected Reward on the Single-Objective Benchmarks}
\label{app:avg-reward}

\begin{figure*}[t]
  \centering
  \includegraphics[width=0.78\textwidth]{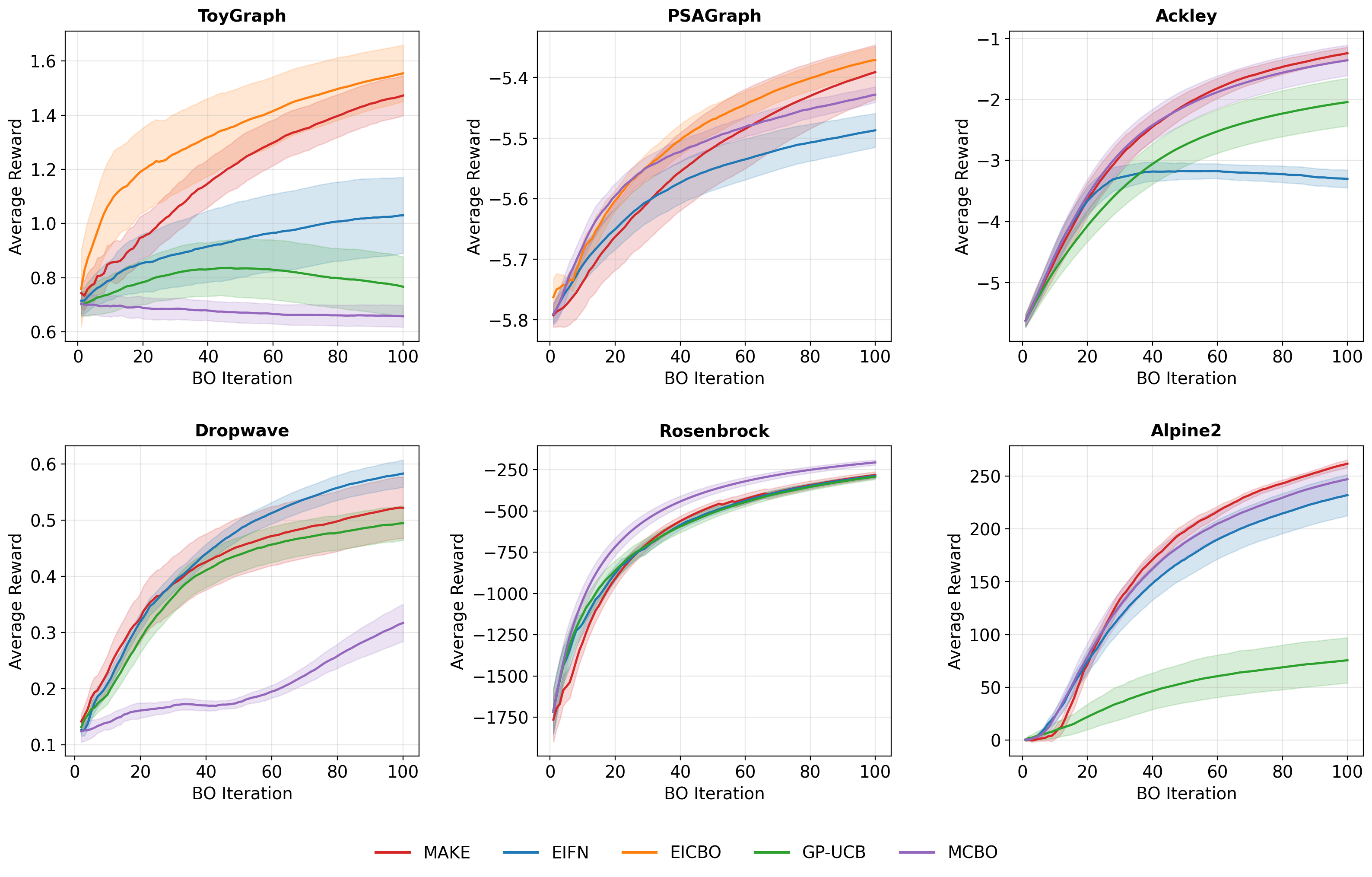}
  \caption{Average expected reward against the number of BO iterations on
  the six single-objective benchmarks. Curves and shaded regions denote
  the mean and variability over 20 runs.}
  \label{fig:avg-reward-6panel}
\end{figure*}

This experiment is identical to the one reported in
Table~\ref{tab:reward-best} and
Figure~\ref{fig:best-reward-6panel}; only the reported
metric changes to the average expected reward
$R_T^{\mathrm{avg}}$ in Section~\ref{sec:exp} in place
of the best-so-far reward.
Figure~\ref{fig:avg-reward-6panel} shows the resulting
trajectories, while Table~\ref{tab:reward-avg} reports
the final average expected reward.
Across the six benchmarks, MAKE achieves 11 statistically
significant wins against
the baselines, demonstrating competitive performance in terms of both incumbent and trajectory-average reward.

\begin{table*}[t]
\centering
\begin{tabular}{lcccccc}
\hline
Method & ToyGraph & PSAGraph & Ackley
& Dropwave & Rosenbrock & Alpine2 \\
\hline

MAKE
& \meanstd{1.472}{0.148}
& \meanstd{-5.391}{0.089}
& \meanstd{-1.240}{0.199}
& \meanstd{0.522}{0.219}
& \meanstd{-282.84}{39.76}
& \bestmeanstd{261.94}{7.03} \\

EIFN
& \meanstd{1.110$^\dagger$}{0.346}
& \meanstd{-5.503$^\dagger$}{0.089}
& \meanstd{-3.584$^\dagger$}{0.470}
& \bestmeanstd{0.596}{0.148}
& \meanstd{-269.05}{21.54}
& \meanstd{211.00$^\dagger$}{46.97} \\

EICBO
& \bestmeanstd{1.562}{0.201}
& \bestmeanstd{-5.368}{0.057}
& -- & -- & -- & -- \\

GP-UCB
& \meanstd{0.771$^\dagger$}{0.319}
& \meanstd{-5.661$^\dagger$}{0.146}
& \meanstd{-1.853$^\dagger$}{1.042}
& \meanstd{0.503}{0.165}
& \meanstd{-250.64$^\ddagger$}{32.67}
& \meanstd{70.17$^\dagger$}{49.99} \\

MCBO
& \meanstd{0.656$^\dagger$}{0.140}
& \meanstd{-5.431}{0.038}
& \bestmeanstd{-1.172$^\ddagger$}{0.483}
& \meanstd{0.343$^\dagger$}{0.120}
& \bestmeanstd{-201.85$^\ddagger$}{31.39}
& \meanstd{242.66$^\dagger$}{24.18} \\

\hline
\end{tabular}
\caption{Average expected reward $R_T^{\mathrm{avg}}$
(mean$\pm$standard deviation over 20 seeds).
The best mean on each benchmark is shown in bold.
$\dagger$/$\ddagger$ indicate that MAKE performs
significantly better/worse than the corresponding
baseline, respectively, according to paired two-sided
Wilcoxon signed-rank tests with Holm correction per
benchmark (adjusted $p<0.05$).}
\label{tab:reward-avg}
\end{table*}

\begin{table*}[t]
\centering
\begin{tabular}{lcccc}
\hline
Method & Synthetic-1 & Synthetic-2
& Health & Credit Approval \\
\hline

MO-MAKE
& \bestmeanstd{2176.73}{22.66}
& \bestmeanstd{8620.95}{698.90}
& \bestmeanstd{7.01}{0.09}
& \bestmeanstd{80.87}{0.62} \\

MO-MCBO
& \meanstd{2170.92}{39.40}
& \meanstd{8280.15}{1358.39}
& \meanstd{6.91$^\dagger$}{0.11}
& \meanstd{80.13$^\dagger$}{0.84} \\

MOCBO
& \meanstd{2130.65$^\dagger$}{43.65}
& \meanstd{8163.89}{1145.87}
& \meanstd{6.49$^\dagger$}{0.36}
& \meanstd{75.27$^\dagger$}{2.96} \\

TSEMO
& \meanstd{2161.11}{24.04}
& \meanstd{7515.39$^\dagger$}{764.91}
& \meanstd{6.89$^\dagger$}{0.17}
& \meanstd{77.97$^\dagger$}{1.01} \\

ParEGO
& \meanstd{2144.18$^\dagger$}{30.72}
& \meanstd{6962.49$^\dagger$}{432.08}
& \meanstd{6.91$^\dagger$}{0.11}
& \meanstd{78.84$^\dagger$}{0.76} \\

\hline
\end{tabular}
\caption{Final hypervolume (mean$\pm$standard deviation
over 20 seeds). Each fixed-kernel baseline uses the
Mat\'ern-5/2 kernel reported by default in its own
original implementation. The best mean on each benchmark
is shown in bold. $\dagger$ indicates that MO-MAKE
performs significantly better than the corresponding
baseline according to paired two-sided Wilcoxon
signed-rank tests with Holm correction per benchmark
(adjusted $p<0.05$).}
\label{tab:hv-all}
\end{table*}


%
\section{Kernel-Ensemble Weight Trajectories}
\label{app:kernel-traj}

Table~\ref{tab:kernel-weight-nodes} summarizes the converged per-node posterior kernel weights on ToyGraph, PSAGraph, Ackley, and Dropwave. Rather than identifying a universally preferred kernel, these results illustrate how MAKE automatically adapts its kernel preference according to the observations available at each mechanism. Depending on the benchmark, the posterior may either concentrate on a single kernel or retain different preferences across mechanisms. For example, Ackley's node~2 converges to Mat\'ern-3/2 whereas other nodes favor RBF, demonstrating that kernel selection is driven by node-level evidence instead of a fixed global preference.

ToyGraph's root node $X$ is omitted from the per-node plots
because its posterior weights remain close to the initial
uniform prior. In PSAGraph, nodes $A$ and $S$ favor RBF early,
while the near-deterministic sigmoid mechanism of cancer
rapidly concentrates its posterior weight on RBF. All three
nodes maintain RBF weights close to one throughout subsequent
optimization and are therefore omitted from the trajectory plots.
In contrast, function-network root nodes (e.g., node~0 in Ackley
and Dropwave) directly model the external input and therefore
exhibit normal posterior adaptation.

\begin{table*}[t]
\centering
\begin{tabular}{llccc}
\hline
Dataset & Node & Dominant kernel & Final weight & $\Delta$(iter1$\to$100) \\
\hline
ToyGraph & 1 ($Z$) & RBF & 0.365$\pm$0.023 & +0.008 \\
 & 2 ($Y$) & Mat\'ern-5/2 & 0.558$\pm$0.023 & +0.227 \\

\hline
PSAGraph & 1 (bmi) & Mat\'ern-3/2 & 0.384$\pm$0.051 & +0.032 \\
 & 2 ($A$) & RBF & 1.000$\pm$0 & +0.002 \\
 & 3 ($S$) & RBF & 0.999$\pm$0.001 & +0.004 \\
 & 4 (cancer) & RBF & 1.000$\pm$0 & +0.004 \\
 & 5 ($Y$) & RBF & 0.570$\pm$0.166 & +0.215 \\
\hline
Ackley & 0 & RBF & 1.000$\pm$0 & +0.527 \\
 & 1 & RBF & 0.887$\pm$0.224 & +0.500 \\
 & 2 & Mat\'ern-3/2 & 1.000$\pm$0 & +1.000 \\
\hline
Dropwave & 0 & RBF & 0.516$\pm$0.477 & +0.120 \\
 & 1 & RBF & 0.999$\pm$0.001 & +0.647 \\
\hline
\end{tabular}
\caption{Per-node MAKE kernel-ensemble weights on ToyGraph, PSAGraph,
Ackley, and Dropwave (mean $\pm$ std across 20 seeds). }
\label{tab:kernel-weight-nodes}
\end{table*}

\begin{figure*}[t]
  \centering
  \includegraphics[width=0.68\textwidth]{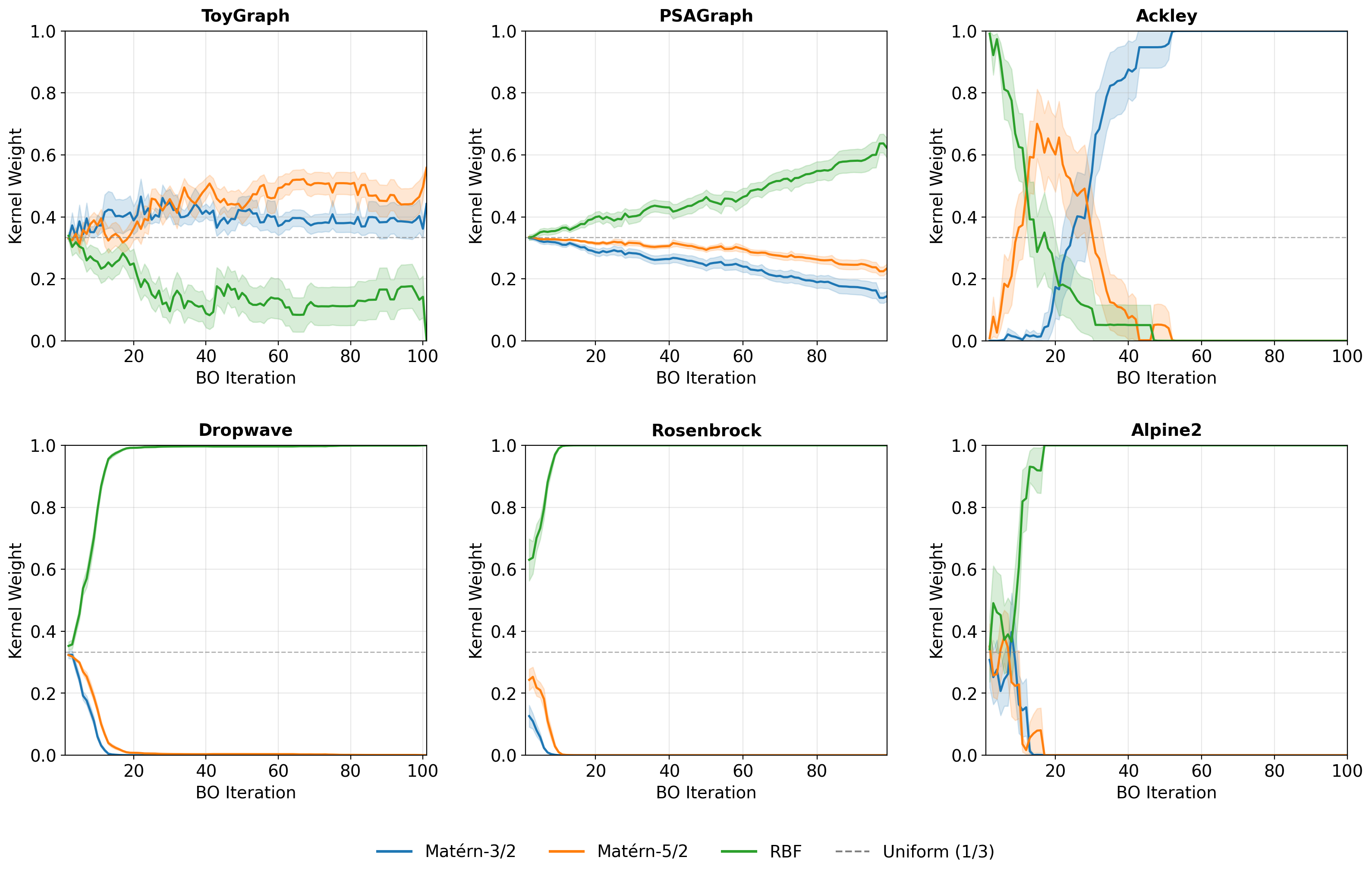}
  \caption{Kernel-ensemble weight against the number of BO iterations
  on the six single-objective benchmarks, aggregated across nodes.
  Curves and shaded regions denote the mean and variability over 20
  seeds.}
  \label{fig:kw-so-overview}
\end{figure*}

For the single-objective benchmarks, Figure~\ref{fig:kw-so-overview} shows the aggregate kernel weight on
all six single-objective benchmarks. ToyGraph, PSAGraph, Ackley, and Dropwave exhibit different kernel preferences across mechanisms, whereas Rosenbrock and Alpine2 consistently converge to the same kernel at all nodes. The per-node breakdown below focuses on the former four benchmarks, where mechanism-specific adaptation is most evident. 

\begin{figure*}[t]
  \centering
  \includegraphics[width=0.46\textwidth]{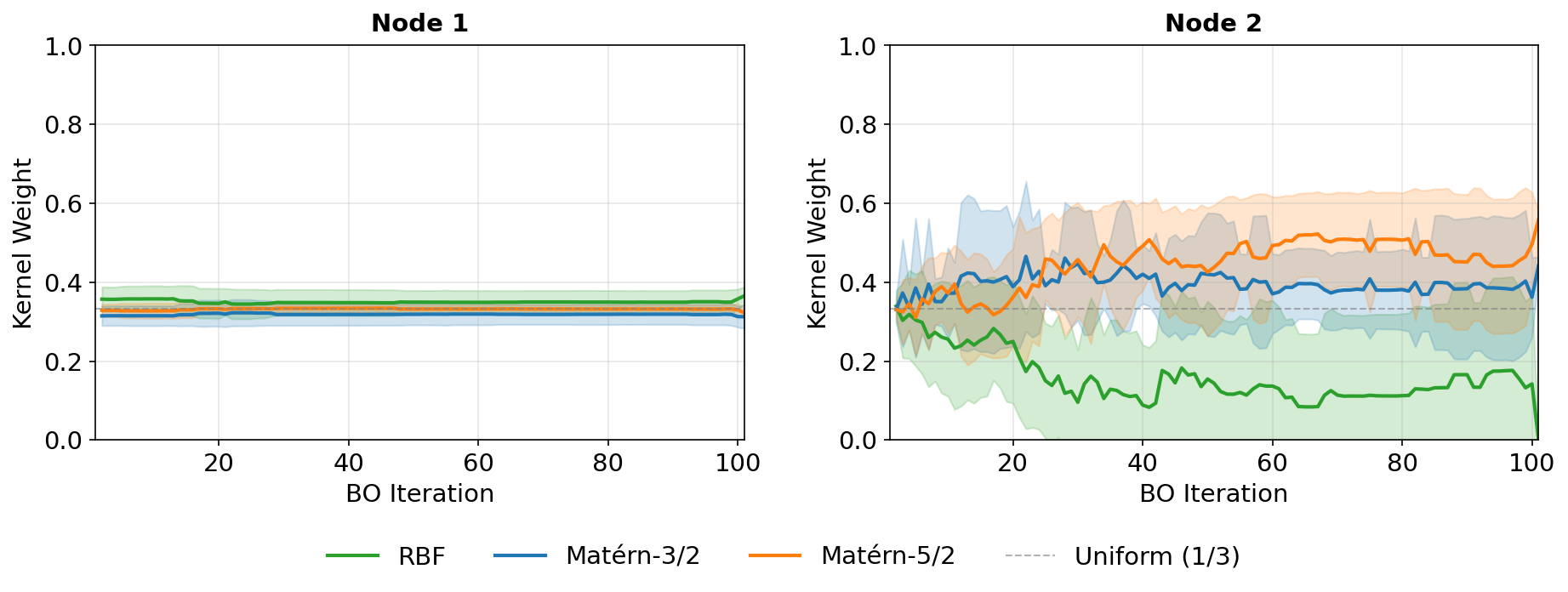}\hfill\includegraphics[width=0.46\textwidth]{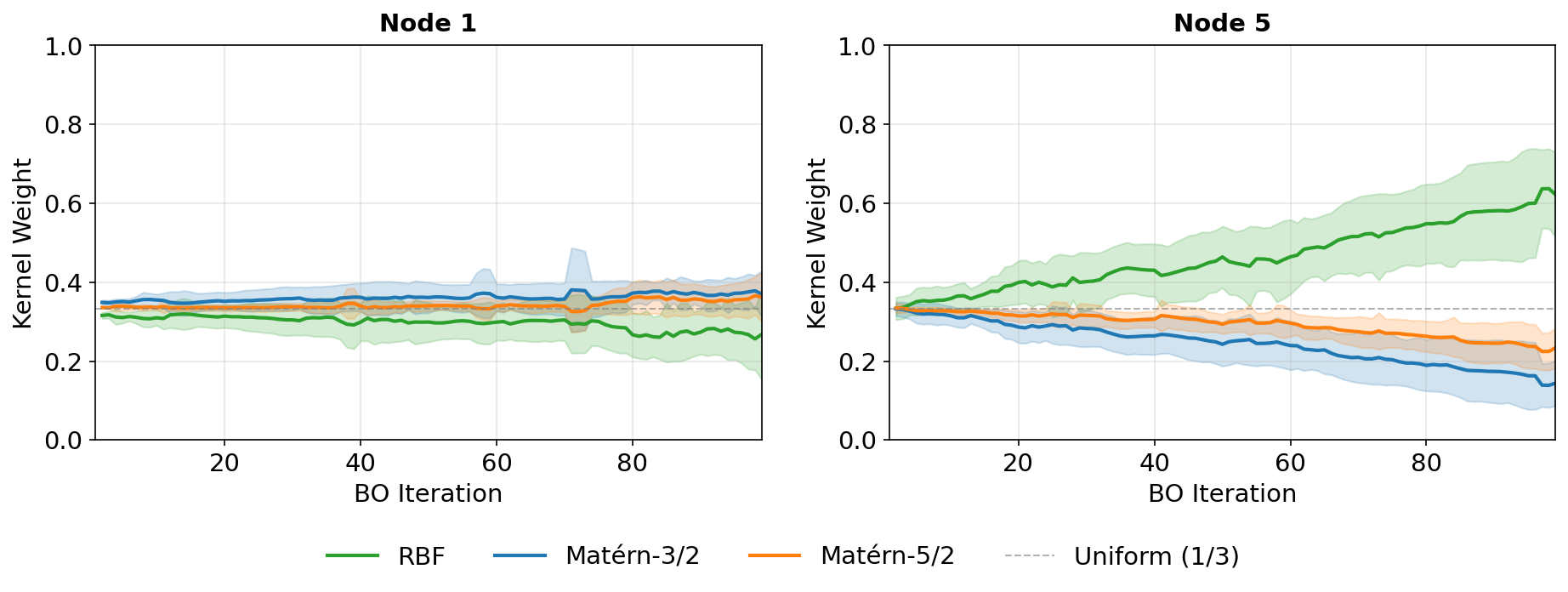}
  \caption{Per-node kernel-ensemble weights on ToyGraph (left, nodes
  $Z$ and $Y$) and PSAGraph (right, nodes bmi and $Y$). Curves and
  shaded regions denote the mean and variability over 20 seeds.}
  \label{fig:kw-toygraph-psagraph}
\end{figure*}

\begin{figure*}[t]
  \centering
  \includegraphics[width=0.6\textwidth]{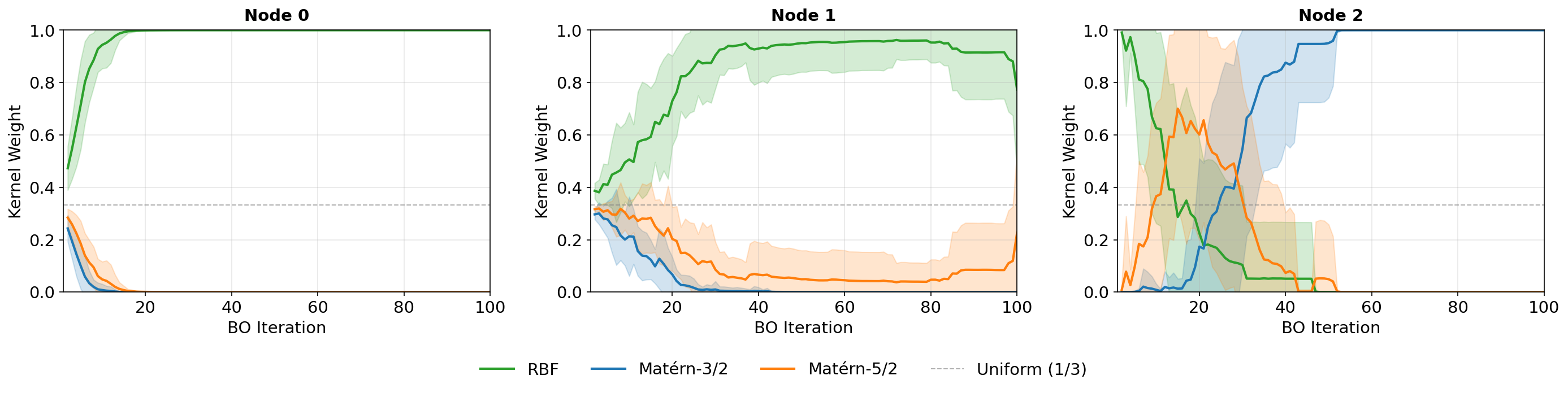}\hfill
  \includegraphics[width=0.40\textwidth]{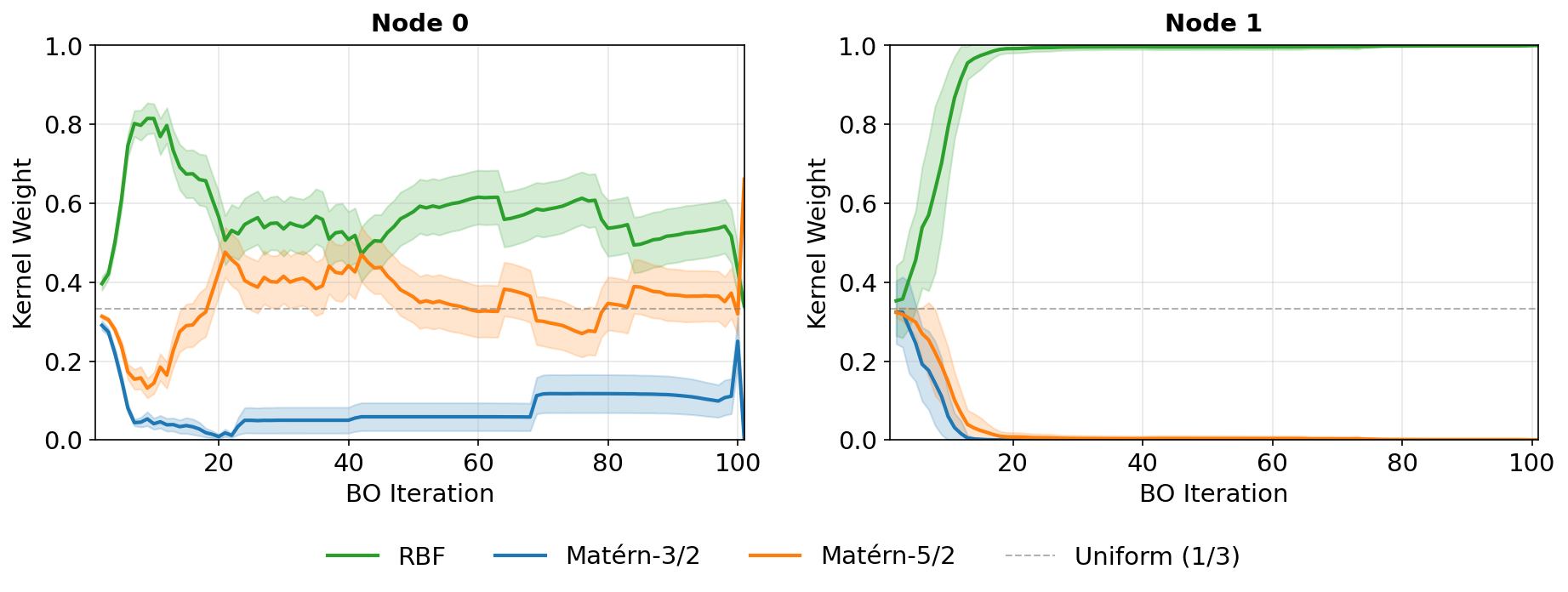}
  \caption{Per-node kernel weights on Ackley (left, nodes 0,
  1, and 2) and Dropwave (right, nodes 0 and 1). Curves and shaded
  regions denote the mean and variability over 20 seeds.}
  \label{fig:kw-ackley-dropwave}
\end{figure*}

Figures~\ref{fig:kw-toygraph-psagraph} and
~\ref{fig:kw-ackley-dropwave} give the per-node trajectories. On ToyGraph, neither node shows the sharp convergence seen elsewhere: node $Z$
stays close to the uniform prior throughout, while node $Y$ drifts mildly toward
Mat\'ern-5/2 without fully converging.
On PSAGraph, node bmi settles on Mat\'ern-3/2 and node $Y$
gradually favors RBF, whereas the omitted nodes $A$, $S$,
and cancer exhibit strong posterior concentration on RBF
from the early iterations.
 Ackley is the clearest case of
node-dependent kernel selection: nodes 0 and 1 converge to RBF while
node 2 converges to Matérn-3/2 after starting close to RBF. On
Dropwave, node 1 converges to RBF while node 0 fluctuates between RBF
and Matérn-5/2 without full convergence.

\begin{figure*}[t]
  \centering
  \includegraphics[width=0.99\textwidth]{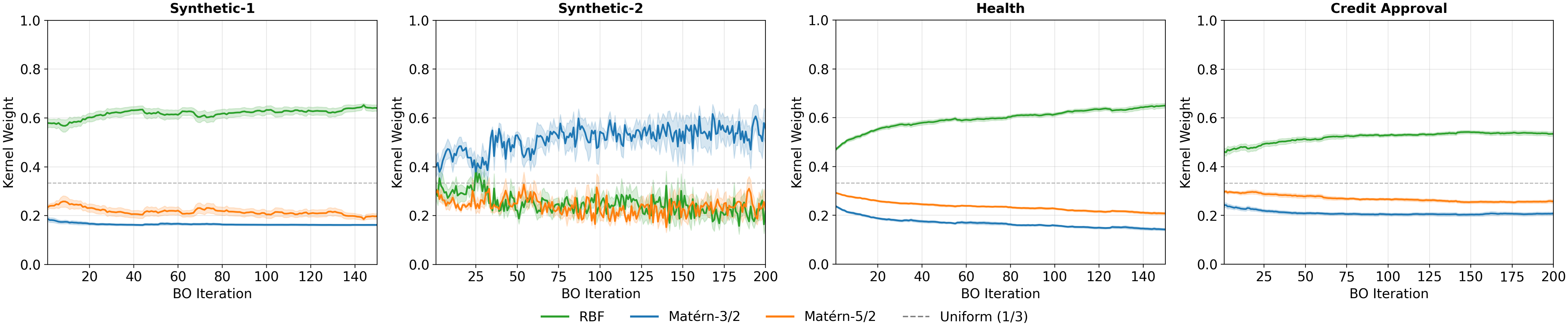}
  \caption{Kernel-ensemble weight against the number of BO iterations
  on the four multi-objective benchmarks, aggregated across nodes.
  Curves and shaded regions denote the mean and variability over 20
  seeds.}
  \label{fig:kw-mo-overview}
\end{figure*}

For multi-objective benchmarks, Figure~\ref{fig:kw-mo-overview} shows the aggregate kernel weight on
all four multi-objective benchmarks. Synthetic-1, Health, and Credit Approval converge consistently to the same kernel across all mechanisms, whereas Synthetic-2 exhibits mechanism-specific kernel preferences. We therefore provide the per-node trajectories only for Synthetic-2, where the adaptive behavior is most apparent.

\begin{figure*}[t]
  \centering
  \includegraphics[width=0.70\textwidth]{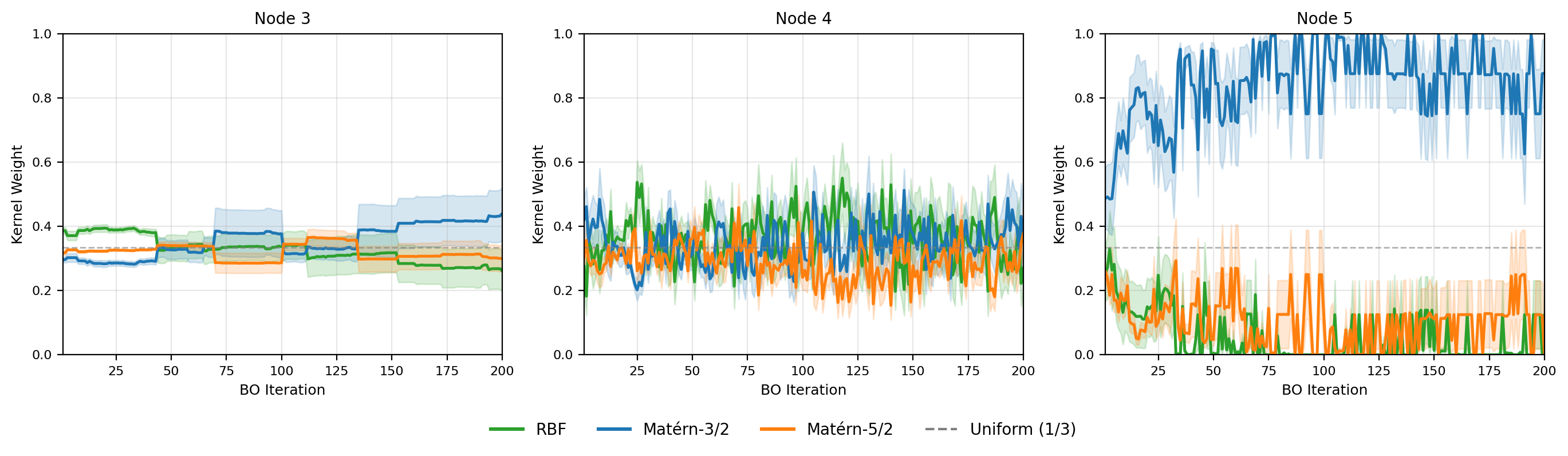}
  \caption{Per-node kernel-ensemble weights on Synthetic-2 (nodes 3,
  4, and 5). Curves and shaded regions denote the mean and variability
  over 20 seeds.}
  \label{fig:kw-synthetic2}
\end{figure*}

Figure~\ref{fig:kw-synthetic2} shows the three competing nodes of
Synthetic-2. Node 4 stays close to the uniform prior throughout, node
3 drifts mildly toward Matérn-3/2 without fully converging, and node 5
converges to Matérn-3/2 within the first 50 iterations and remains
there. The remaining nodes of Synthetic-1, Health, and Credit Approval
are omitted because their trajectories match the RBF-dominant pattern
already visible in Figure~\ref{fig:kw-mo-overview}.

\section{MAKE against Each Baseline's Best-Case Kernel}
\label{app:bestkernel}

\begin{figure*}[t!]
  \centering
  \includegraphics[width=0.78\textwidth]{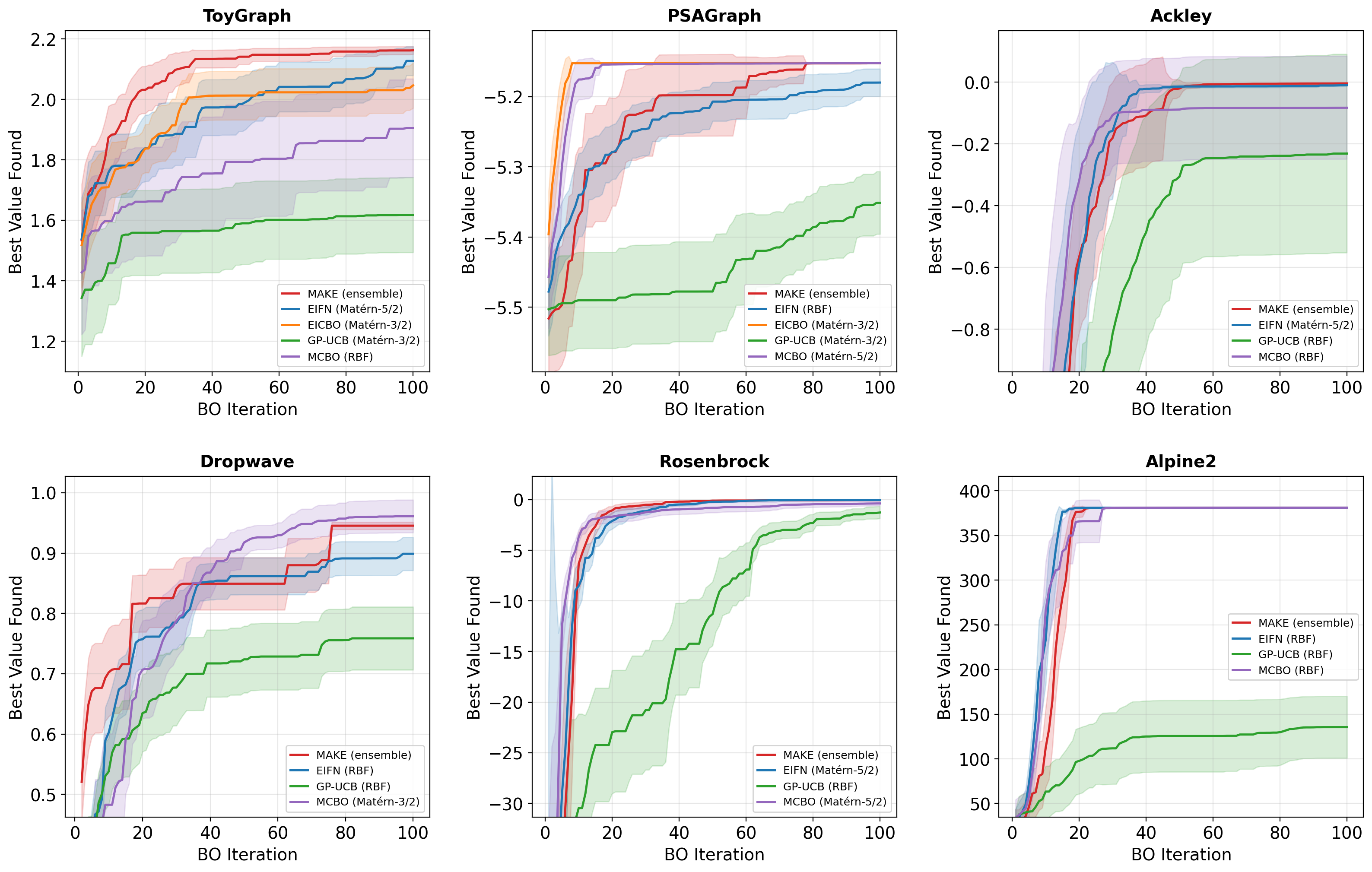}
  \caption{Best expected reward against the number of BO iterations on
  the six single-objective benchmarks, with every fixed-kernel baseline
  restricted to the kernel that empirically reached the highest final
  best reward on that benchmark. Curves and shaded regions denote the
  mean and variability over 20 runs.}
  \label{fig:best-reward-bestkernel}
\end{figure*}

\begin{figure*}[t!]
  \centering
  \includegraphics[width=0.99\textwidth]{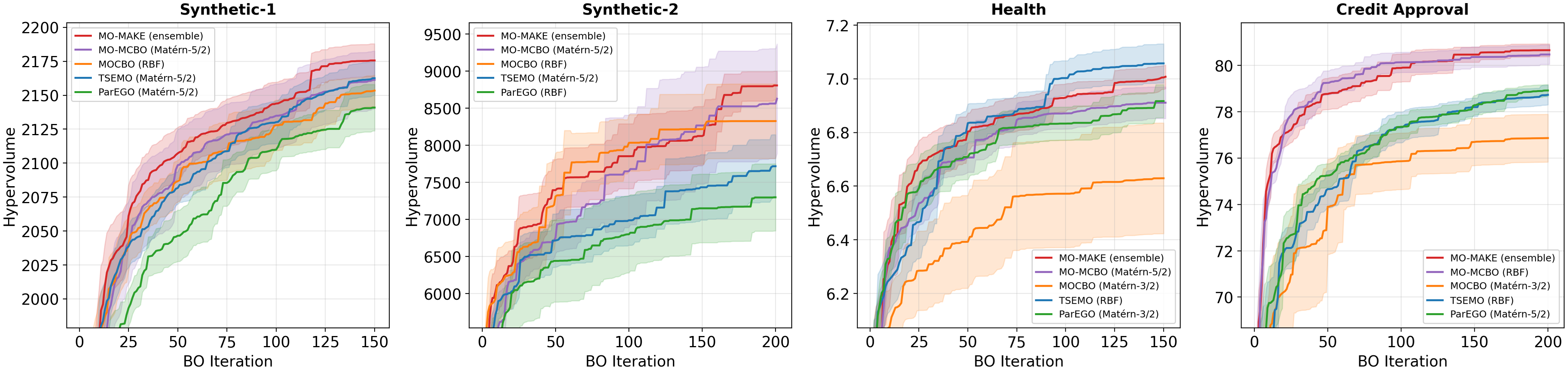}
  \caption{Hypervolume against the number of BO iterations on the four
  multi-objective benchmarks, with every fixed-kernel baseline restricted
  to the kernel that empirically reached the highest final hypervolume on
  that benchmark. Curves and shaded regions denote the mean and
  variability over the reported seeds.}
  \label{fig:hv-bestkernel}
\end{figure*}

The main results restrict every fixed-kernel baseline to the kernel
reported in its own original paper. Here we instead give each baseline
the benefit of hindsight: for every dataset and every baseline, we scan
the three kernels in the MAKE dictionary and keep whichever one reaches
the highest final performance for that baseline on that dataset. This is
an oracle comparison, since the winning kernel is chosen after seeing the
outcome and can differ across. Figure~\ref{fig:best-reward-bestkernel}
and Figure~\ref{fig:hv-bestkernel} show the resulting curves; the legend
inside each panel names the kernel that was actually selected for every
non-MAKE curve, since that choice is not shared across panels. Even under
this best-case treatment of the baselines, MAKE remains competitive with
or ahead of every baseline on nearly every benchmark, while never having
to search over kernels itself since the ensemble reweights its three members
from data as the run proceeds, reaching a level of performance that a
fixed-kernel model only matches when its kernel happens to be chosen
correctly in advance.

\section{Ablation: Adaptive versus Fixed Kernel-Ensemble Weights}
\label{app:extra-exp}

The kernel ensemble, in both MAKE and its multi-objective extension, reweights its three base kernels at every node from the
per-kernel model evidence. This section isolates the contribution of that
reweighting mechanism by comparing it against a variant in which the three
weights are pinned at $1/3$ for the entire run.We rerun two settings using a
fresh set of ten seeds, and every benchmark launches two variants,
\emph{Ensemble} (the method as proposed) and \emph{Fixed} (weights frozen at
$1/3$), keeping every other setting identical to that benchmark's
main-experiment configuration.

For the single-objective benchmarks we report the average expected reward
$R_T^{\mathrm{avg}}$ in Section~\ref{sec:exp} rather than the
incumbent-based reward of Table~\ref{tab:reward-best}, within a
$100$-iteration budget the incumbent saturates on several benchmarks, so it
can no longer distinguish the two weighting schemes, while $R_T^{\mathrm{avg}}$
aggregates the full trajectory. For the multi-objective benchmarks we report
final hypervolume directly, since hypervolume already accumulates the
discovered Pareto front rather than tracking a single incumbent point and does
not saturate the same way. Table~\ref{tab:kernel-weight-ablation-so} and
Table~\ref{tab:kernel-weight-ablation-mo} report both metrics at the end of
the budget, averaged over the ten seeds, together with a paired $t$-test per
benchmark; a Wilcoxon signed-rank test agrees with every conclusion below. In
the single-objective setting, Ensemble weighting gives a significant
improvement on Alpine2, Ackley, and Rosenbrock ($p<0.001$, $p<0.001$, and
$p=0.003$, respectively), while Dropwave, ToyGraph, and PSAGraph show no
significant difference ($p=0.76$, $p=0.44$, and $p=0.36$, respectively). The
multi-objective setting shows a similar pattern, Ensemble gives a significant
improvement on Synthetic-1 and Health ($p=0.027$ and $p=0.042$), while
Synthetic-2 and Credit Approval show no significant difference ($p=0.651$ and
$p=0.318$).

\begin{table}[t]
\centering
\small
\renewcommand{\arraystretch}{1.15}
\setlength{\tabcolsep}{4pt}
\begin{tabular}{lccc}
\hline
Benchmark & Ensemble & Fixed $1/3$ & $p$ \\
\hline
Dropwave   & 0.652$\pm$0.081 & 0.643$\pm$0.084 & 0.759 \\
Alpine2    & \textbf{264.626$\pm$4.187} & 218.280$\pm$13.265 & $<0.001$ \\
Ackley     & \textbf{-3.229$\pm$0.274} & -3.918$\pm$0.179 & $<0.001$ \\
Rosenbrock & \textbf{-269.613$\pm$36.843} & -322.375$\pm$46.482 & 0.003 \\
ToyGraph   & 0.874$\pm$0.287 & 0.842$\pm$0.263 & 0.442 \\
PSAGraph   & -5.445$\pm$0.071 & -5.470$\pm$0.049 & 0.360 \\
\hline
\end{tabular}
\caption{Average expected reward $R_T^{\mathrm{avg}}$ at $T=100$
(mean$\pm$std over 10 seeds) on the single-objective benchmarks, using
MAKE's RFF/Matheron pathwise implementation of Thompson Sampling. Bold
marks a statistically significant improvement (paired $t$-test, $p<0.05$).}
\label{tab:kernel-weight-ablation-so}
\end{table}

\begin{table}[t]
\centering
\small
\renewcommand{\arraystretch}{1.15}
\setlength{\tabcolsep}{4pt}
\begin{tabular}{lccc}
\hline
Benchmark & Ensemble & Fixed $1/3$ & $p$ \\
\hline
Synthetic-1     & \textbf{2176.14$\pm$20.11} & 2148.83$\pm$30.29 & 0.027 \\
Synthetic-2     & 7996.74$\pm$844.35 & 8236.64$\pm$1036.61 & 0.651 \\
Health          & \textbf{6.85$\pm$0.14} & 6.76$\pm$0.08 & 0.042 \\
Credit Approval & 79.59$\pm$1.62 & 80.13$\pm$0.89 & 0.318 \\
\hline
\end{tabular}
\caption{Final hypervolume (mean$\pm$std over 10 seeds) on the
multi-objective benchmarks. Bold marks a statistically significant
improvement (paired $t$-test, $p<0.05$).}
\label{tab:kernel-weight-ablation-mo}
\end{table}

\begin{table*}[t]
\centering
\begin{tabular}{lccc}
\hline
Benchmark & POMIS & Full set & \#MIS \\
\hline
Synthetic-1 & $\{X_1,X_2\}$ & $\{X_1,X_2,X_3,X_4\}$ & 15 \\
Synthetic-2 & $\{X_1,X_2,X_3\}$, $\{X_2,X_3\}$ & $\{X_1,X_2,X_3,X_4\}$ & 15 \\
Health & $\{\mathrm{bmi},\mathrm{aspirin}\}$ & $\{\mathrm{ci},\mathrm{weight},\mathrm{bmi},\mathrm{aspirin}\}$ & 1$^\ddagger$ \\
Credit Approval & $\{\mathrm{amount},\mathrm{income},\mathrm{savings}\}$ & $\{\mathrm{edu},\mathrm{amount},\mathrm{income},\mathrm{savings}\}$ & 11 \\
\hline
\end{tabular}
\caption{Composition of the three exploration-set families. Health's MIS
coincides with its POMIS by the benchmark's own specification rather
than by independent computation.}
\label{tab:expset-composition}
\end{table*}

\begin{figure*}[t]
  \centering
  \includegraphics[width=0.99\textwidth]{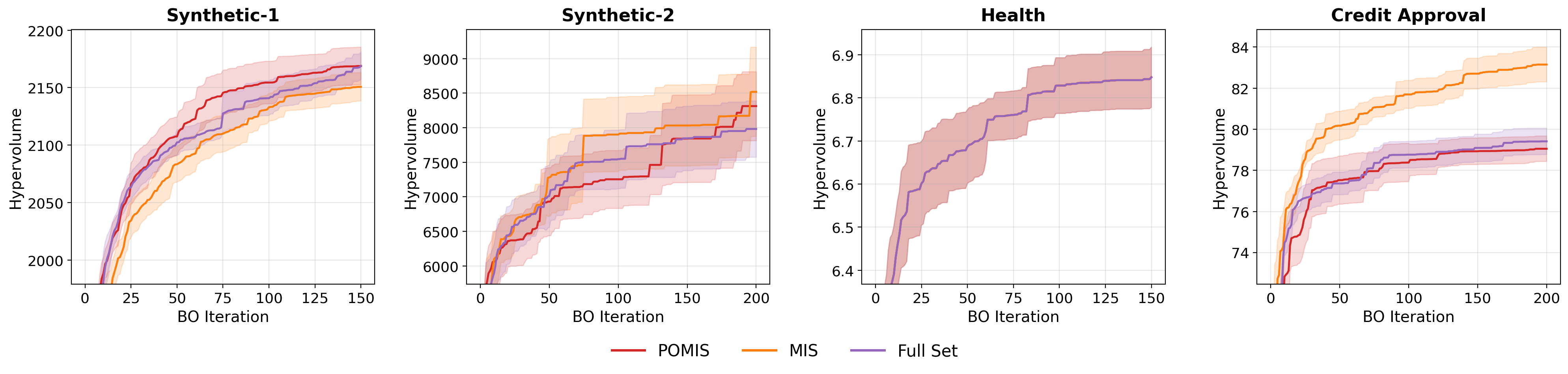}
  \caption{Hypervolume against the number of BO iterations for
  MO-MAKE under the three exploration-set choices, on the four
  multi-objective benchmarks. Curves and shaded regions denote the mean
  and half a standard deviation over seeds.}
  \label{fig:expset-ablation}
\end{figure*}

\begin{table*}[t]
\centering
\begin{tabular}{lccc}
\hline
Benchmark & Per-Node & Shared & $p$ \\
\hline
Dropwave   & 0.546$\pm$0.190 & 0.562$\pm$0.212 & 0.856 \\
Alpine2    & 265.672$\pm$8.739 & 262.978$\pm$4.990 & 0.366 \\
Ackley     & \textbf{-1.247$\pm$0.263} & -1.729$\pm$0.353 & $<0.001$ \\
Rosenbrock & \textbf{-227.547$\pm$28.968} & -246.038$\pm$33.361 & 0.044 \\
ToyGraph   & 1.262$\pm$0.239 & 1.256$\pm$0.300 & 0.947 \\
PSAGraph   & -5.409$\pm$0.105 & -5.493$\pm$0.180 & 0.111 \\
\hline
\end{tabular}
\caption{Average expected reward $R_T^{\mathrm{avg}}$ at $T=100$
(mean$\pm$std over 10 seeds) on the single-objective benchmarks,
per-node independent kernel draws versus one kernel shared across the
whole graph. Bold marks a statistically significant improvement
(paired $t$-test, $p<0.05$).}
\label{tab:per-node-kernel-ablation}
\end{table*}
\begin{table*}[!t]
\centering
\setlength{\tabcolsep}{10pt}
\begin{tabular}{lcccccc}
\hline
Method
& ToyGraph
& PSAGraph
& Ackley
& Dropwave
& Rosenbrock
& Alpine2 \\
\hline

MAKE
& 106$\pm$6
& 197$\pm$35
& 785$\pm$191
& 114$\pm$3
& 803$\pm$97
& 621$\pm$16 \\

EIFN
& 669$\pm$63
& 3601$\pm$1030
& 806$\pm$78
& 295$\pm$18
& 3458$\pm$349
& 4332$\pm$708 \\

EICBO
& 43$\pm$15
& 68$\pm$9
& --
& --
& --
& -- \\

GP-UCB
& 158$\pm$22
& 246$\pm$68
& 229$\pm$40
& 89$\pm$7
& 145$\pm$5
& 364$\pm$70 \\

MCBO
& 945$\pm$29
& 2329$\pm$30
& 4075$\pm$1752
& 348$\pm$21
& 4674$\pm$435
& 7256$\pm$513 \\

\hline
\end{tabular}
\caption{Wall-clock time of a single run in seconds (mean$\pm$standard
  deviation) on the single-objective benchmarks, over $T=100$ BO
  iterations and the same 20 seeds as
  Table~\ref{tab:reward-best}}
\label{tab:runtime-so}
\end{table*}

\begin{table*}[t]
\centering
\small
\setlength{\tabcolsep}{3.5pt}
\begin{tabular}{lcccc}
\hline
Method & Synthetic-1 & Synthetic-2 & Health & Credit \\
\hline
MO-MAKE & 1006$\pm$225 & 5253$\pm$1064 & 1862$\pm$186 & 604$\pm$61 \\
MO-MCBO & 1144$\pm$369 & 4971$\pm$727  & 2109$\pm$297 & 517$\pm$57 \\
MOCBO   & 936$\pm$381  & 1709$\pm$914  & 1360$\pm$414 & 2106$\pm$1975 \\
TSEMO   & 110$\pm$4    & 147$\pm$32    & 103$\pm$16   & 162$\pm$44 \\
ParEGO  & 1469$\pm$76  & 2393$\pm$441  & 1731$\pm$421 & 3051$\pm$804 \\
\hline
\end{tabular}
\caption{Wall-clock time of a single run in seconds
  (mean$\pm$standard deviation) on the multi-objective benchmarks.}
\label{tab:runtime-mo}
\end{table*}

\section{Ablation: Sensitivity to the Kernel Dictionary}
\label{app:dictionary-ablation}

We investigate the sensitivity of MAKE to the composition and size
of the kernel dictionary. Starting from the default dictionary
$\mathcal{K}=\{\mathrm{RBF},\mathrm{Mat\acute{e}rn}\text{-}3/2,
\mathrm{Mat\acute{e}rn}\text{-}5/2\}$, we consider five variants:
removing each of the three kernels individually, adding a
Mat\'ern-1/2 kernel, and using Mat\'ern-1/2 alone.
All variants are evaluated on the six single-objective benchmarks
using 10 random seeds, with all other experimental
settings held fixed.

\begin{table*}[!t]
\centering
\begin{tabular}{llcccccc}
\hline
Benchmark & Metric & MAKE & w/o RBF & w/o M32
& w/o M52 & +M12 & M12 only \\
\hline

ToyGraph
& Best & 2.158 & 2.171 & 2.104
& 2.163 & 2.171 & 2.174 \\
& Avg & 1.464 & 1.485 & 1.329
& 1.412 & 1.499 & 1.518 \\

\hline

PSAGraph
& Best & -5.1531 & -5.1535 & -5.1527
& -5.1529 & -5.1526 & -5.1573 \\
& Avg & -5.464 & -5.476 & -5.440
& -5.433 & -5.452 & -5.537 \\

\hline

Ackley
& Best & -0.0221 & -0.0133 & -0.0371
& -0.0392 & -0.0218 & -2.268$^\dagger$ \\
& Avg & -3.463 & -3.411 & -3.928$^\dagger$
& -3.565 & -3.422 & -4.494$^\dagger$ \\

\hline

Dropwave
& Best & 0.829 & 0.669 & 0.792
& 0.857 & 0.854 & 0.954 \\
& Avg & 0.641 & 0.533 & 0.582
& 0.646 & 0.655 & 0.458$^\dagger$ \\

\hline

Rosenbrock
& Best & -0.045 & -0.044 & -0.031
& -0.046 & -0.031 & -20.46$^\dagger$ \\
& Avg & -282.8 & -287.6 & -274.6
& -283.0 & -274.6 & -551.6$^\dagger$ \\

\hline

Alpine2
& Best & 381.143 & 381.141 & 381.142
& 381.142 & 381.143 & 183.50$^\dagger$ \\
& Avg & 261.9 & 212.2$^\dagger$ & 263.1
& 261.2 & 261.5 & 15.6$^\dagger$ \\

\hline
\end{tabular}
\caption{Sensitivity to the kernel dictionary on the six
single-objective benchmarks.}
\label{tab:dictionary-ablation}
\end{table*}

As shown in Table~\ref{tab:dictionary-ablation}, adding
Mat\'ern-1/2 to the default dictionary results in no statistically
significant differences across all twelve benchmark-metric
comparisons, demonstrating robustness to dictionary enlargement
in this experiment. Removing individual kernels yields no
significant differences in 34 out of 36 comparisons.
The two exceptions highlight the importance of dictionary
composition: removing RBF reduces the average reward on Alpine2
from $261.9$ to $212.2$, while removing Mat\'ern-3/2 reduces
the average reward on Ackley from $-3.463$ to $-3.928$.
Using Mat\'ern-1/2 alone results in significantly worse performance
in seven out of twelve comparisons. No alternative dictionary
significantly outperforms the default MAKE configuration.
These results support the use of a diverse kernel dictionary
whose posterior weights adapt to the observed data.

\section{Ablation: Kernel Selection Strategies}
\label{app:kernel-selection-ablation}

To isolate the effect of adaptive kernel selection, we compare
MAKE with four variants under the same TS acquisition:
three fixed-kernel variants using RBF, Mat\'ern-3/2, and
Mat\'ern-5/2, respectively, and an Argmax variant that
deterministically selects the kernel with the largest posterior
weight at each node instead of sampling the kernel index.
All variants share the same initial designs and experimental
settings and are evaluated over 20 paired random seeds on
all six single-objective benchmarks.

\begin{table*}[!t]
\centering
\begin{tabular}{llccccc}
\hline
Benchmark & Metric & MAKE & RBF & M32 & M52 & Argmax \\
\hline

ToyGraph
& Best & 2.162 & 2.153 & 2.140 & 2.174 & 2.130 \\
& Avg & 1.472 & 1.023$^\dagger$ & 1.454 & 1.455 & 1.478 \\

\hline

PSAGraph
& Best & -5.1531 & -5.1577 & -5.1532 & -5.1530 & -5.1530 \\
& Avg & -5.462 & -5.454 & -5.487 & -5.463 & -5.444 \\

\hline

Ackley
& Best & -0.020 & -0.180$^\dagger$ & -0.027 & -0.031 & -0.031 \\
& Avg & -3.454 & -4.366$^\dagger$ & -2.868$^\ddagger$
& -3.864$^\dagger$ & -3.536 \\

\hline

Dropwave
& Best & 0.819 & 0.826 & 0.824 & 0.829 & 0.821 \\
& Avg & 0.615 & 0.567 & 0.642 & 0.626 & 0.608 \\

\hline

Rosenbrock
& Best & -0.046 & -0.082 & -0.149$^\dagger$ & -0.042 & -0.055 \\
& Avg & -291.0 & -293.1 & -325.8 & -302.1 & -275.4 \\

\hline

Alpine2
& Best & 381.143 & 381.143 & 373.563$^\dagger$
& 381.138$^\dagger$ & 381.143 \\
& Avg & 259.0 & 260.7 & 164.7$^\dagger$
& 204.9$^\dagger$ & 259.1 \\

\hline
\end{tabular}
\caption{Comparison of kernel selection strategies under the
same TS acquisition on the six single-objective benchmarks.
Results are averaged over 20 paired seeds.
$\dagger$ and $\ddagger$ indicate that MAKE significantly
outperforms and underperforms the corresponding variant,
respectively, according to paired two-sided Wilcoxon
signed-rank tests with Holm correction ($p<0.05$).}
\label{tab:kernel-selection-ablation}
\end{table*}

As shown in Table~\ref{tab:kernel-selection-ablation},
MAKE achieves nine statistically significant wins and only
one significant loss across the 36 comparisons with fixed-kernel
variants. In particular, the appropriate kernel varies across
benchmarks: RBF underperforms on Ackley, while Mat\'ern-3/2
and Mat\'ern-5/2 underperform on Alpine2.
The comparison with Argmax yields no statistically significant
differences across the twelve benchmark-metric comparisons.
Even when the posterior weights concentrate on a single
kernel, they encode data-driven, mechanism-specific kernel
preferences rather than a kernel choice fixed in advance.
These results highlight the benefit of adaptive kernel
selection beyond mixture averaging alone.

\section{Ablation: Acquisition Function}
\label{app:acquisition-ablation}

To isolate the effect of TS, we retain the same mechanism-adaptive
GP ensemble surrogate and replace TS with a UCB-based acquisition.
We consider three confidence scaling parameters,
$\beta=0.05$, $0.5$, and $5$.
All variants share the same initial designs and experimental
settings and are evaluated over 20 paired random seeds on
all six single-objective benchmarks.

\begin{table*}[!t]
\centering
\begin{tabular}{lcccc}
\hline
Benchmark & MAKE (TS) & UCB ($\beta=0.05$)
& UCB ($\beta=0.5$) & UCB ($\beta=5$) \\
\hline

ToyGraph
& 2.162
& 1.662$^\dagger$
& 1.533$^\dagger$
& 1.708$^\dagger$ \\

PSAGraph
& -5.1531
& -5.2485$^\dagger$
& -5.2235$^\dagger$
& -5.1521$^\ddagger$ \\

Ackley
& -0.0196
& -0.2106
& -0.0075$^\ddagger$
& -2.0077$^\dagger$ \\

Dropwave
& 0.819
& 0.489$^\dagger$
& 0.465$^\dagger$
& 0.971$^\ddagger$ \\

Rosenbrock
& -0.046
& -2.477$^\dagger$
& -0.584$^\dagger$
& -0.097$^\dagger$ \\

Alpine2
& 381.143
& 370.947$^\dagger$
& 381.141
& 381.139 \\

\hline
\end{tabular}
\caption{Comparison of TS and UCB using the same mechanism-adaptive
GP ensemble surrogate. }
\label{tab:acquisition-ablation}
\end{table*}

As shown in Table~\ref{tab:acquisition-ablation},
TS achieves twelve statistically significant wins and three
significant losses across the eighteen comparisons.
The preferred UCB confidence parameter varies across benchmarks.
For example, $\beta=0.5$ yields the highest final reward among
the UCB variants on Ackley, whereas $\beta=5$ performs best
among them on Dropwave and PSAGraph.
These results demonstrate the competitive performance of TS
without requiring the calibration of a UCB confidence parameter.
Together with the kernel selection ablation in
Appendix~\ref{app:kernel-selection-ablation}, they support
the contributions of both adaptive kernel selection and
the TS acquisition to the performance of MAKE.

\section{Ablation: Sensitivity to the Choice of Exploration Set}
\label{app:expset-ablation}

The main multi-objective experiments restrict MO-MAKE to the
possibly-optimal minimal intervention family POMIS. This section
isolates the contribution of that restriction by rerunning MO-MAKE
under two alternative candidate families on the same four benchmarks: a
minimal intervention set (MIS) satisfying the graph-theoretic minimality
condition of \citep{lee2018scb} without the possibly-optimal restriction,
and the full set of manipulable variables, with no causal restriction at
all. Each variant uses a fresh set of ten seeds per benchmark and is
otherwise identical to the configuration used for Table~\ref{tab:hv-all},
and the total number of initial interventional points is fixed across the
three variants of a given benchmark.

The three families differ in size and composition across benchmarks, as
summarized in Table~\ref{tab:expset-composition}. Synthetic-1, Health,
and Credit Approval each have a single POMIS that is a strict subset of
the full manipulable set for that benchmark, while Synthetic-2 is the
only benchmark whose POMIS contains more than one candidate set. Health's
original specification \citep{bhatija2025mocbo} does not define a MIS
distinct from its POMIS for this graph, so we use the same set for both
arms, as the benchmark does; the other three benchmarks use an
independently computed MIS family.

As shown in Figure~\ref{fig:expset-ablation}, the three curves coincide
exactly at every iteration on Health, and on Credit Approval the POMIS
and full-set curves closely track each other while MIS separates from both. Both
patterns follow from the graph rather than from the ablation itself: in
Health, ci and weight affect the two objectives only through bmi, and in
Credit Approval edu affects both objectives only through income. Since
bmi and income are themselves members of POMIS and are therefore
intervened on directly in every arm, a do-intervention overrides the
structural equation of the intervened node, so the extra variables the
full set adds beyond POMIS cannot affect the propagated outcome.
Synthetic-1 has the same structure, and the figure shows its POMIS and
full-set curves nearly overlapping, with only a small residual gap
attributable to the higher-dimensional joint search. Synthetic-2 does
not follow this pattern, since its POMIS is a family of two candidate
sets rather than a single subset of the full manipulable variables, and
the figure shows its POMIS and full-set curves visibly diverging.

MIS follows a different pattern in the figure: it is outperformed by
both POMIS and the full set on Synthetic-1, matches them by construction
on Health, and outperforms both on Credit Approval and, more sharply on
Synthetic-2.

These results support two separate conclusions. MO-MAKE is robust to
over-specification of the intervention family: Figure~\ref{fig:expset-ablation}
shows that replacing POMIS with the full set of manipulable variables
costs essentially nothing on three of the four benchmarks. This
robustness does not extend to an arbitrary minimal intervention set,
since MIS performs worse than POMIS on one benchmark and better on
two others; the direction of this effect is not consistent across
benchmarks, so a minimal set chosen without the possibly-optimal
restriction is not a reliable substitute for POMIS.

\section{Ablation: Per-Node versus Network-Shared Kernel Selection}
\label{app:per-node-ablation}

MAKE draws a kernel identity at every node independently, weighting
the three base kernels by that node's own evidence. This ablation
tests whether that independence is necessary. We compare it against a
variant that pools the per-node log marginal likelihoods across the
whole graph by summing them, forms a single softmax over the three
base kernels from the pooled evidence, and draws one kernel index per
BO round that is broadcast to every node. We call the two variants
\emph{Per-Node} (the method as proposed) and \emph{Shared}. This
ablation is orthogonal to the one in Section~\ref{app:extra-exp}: both
variants here use the same evidence-based weighting, and differ only
in whether that evidence is used independently at each node or pooled
into a single graph-wide draw. We rerun MAKE on all six
single-objective benchmarks with a fresh set of ten seeds.

As in Section~\ref{app:extra-exp}, the incumbent reward gives no
discrimination here: at the end of the $100$-iteration budget,
Per-Node and Shared are statistically indistinguishable on every one
of the six benchmarks, since the budget is enough for both variants to
eventually locate a comparably good incumbent. We therefore report the
average expected reward $R_T^{\mathrm{avg}}$ in
Section~\ref{sec:exp}, which aggregates the full
trajectory rather than the single best point found.
Table~\ref{tab:per-node-kernel-ablation} reports this metric at
$T=100$, averaged over the ten seeds, together with a paired $t$-test
per benchmark; a Wilcoxon signed-rank test agrees with every
conclusion below.

Per-Node attains a higher average reward than Shared on five of the
six benchmarks, and the gap reaches significance on two of them,
Ackley ($p<0.001$) and Rosenbrock ($p=0.044$). On the sixth, Dropwave,
the two variants are a statistical tie, with the sign reversed by a
negligible and non-significant margin ($p=0.856$). This pattern is
consistent with the per-node kernel behavior already reported in
Appendix~\ref{app:kernel-traj}: Ackley is the benchmark identified
there as the clearest case of node-dependent kernel selection, where
different nodes converge to different kernels rather than to a common
one, and it is also the benchmark with the largest gap in
Table~\ref{tab:per-node-kernel-ablation}. Pooling evidence into a
single graph-wide draw forces every node to follow the same choice on
every round, so a round in which the pooled vote is wrong for one node
makes the whole graph's surrogate wrong for that round; independent
draws remove this coupling, since a disagreement at one node never
overrules another node's correct identification. The remaining
benchmarks show a weaker or negligible effect because their nodes
either agree on a common kernel from early on or never fully commit to
one, leaving little disagreement for a shared draw to lose. Node-level
kernel disagreement is therefore what per-node independence is
protecting: where it is absent, sharing one draw across the graph
costs nothing, and where it is present, sharing it costs a
statistically significant fraction of the average reward.

%
\section{Wall-Clock Runtime}
\label{app:runtime}

Tables~\ref{tab:runtime-so} and~\ref{tab:runtime-mo} report the
wall-clock time of one optimization run for every method reported in
Section~\ref{sec:exp}, measured on the same runs that produce those
results. The additional computational overhead introduced by the kernel ensemble remains modest in practice, although MAKE fits $|{\cal K}|=3$ GPs at each node
instead of one, it runs faster than the single-kernel MCBO baseline on
every single-objective benchmark and
in the multi-objective setting it stays within $17\%$ of MO-MCBO. The
ensemble weights reuse the log marginal likelihoods that the GP fits
already return, and TS replaces the inner acquisition optimization with a single posterior draw, so part of the additional GP fitting cost is offset during acquisition optimization. Overall, the empirical results indicate that the improved optimization performance of MAKE is achieved with only a moderate increase in practical computational cost.

These are wall-clock times, so they also record how each run was
executed rather than the algorithms alone and they could be affected by many factors, like sharing machines or batches launch. The results are therefore intended to characterize the practical computational overhead of the kernel ensemble rather than provide a strict ranking of algorithmic efficiency.

\end{document}